\RequirePackage{multicol}
\documentclass[10pt,twocolumn,letterpaper]{article}
\usepackage[pagenumbers]{cvpr}
\usepackage{array}
\usepackage{microtype}

\definecolor{cvprblue}{rgb}{0.21,0.49,0.74}
\usepackage[breaklinks,colorlinks,allcolors=cvprblue]{hyperref}
\hypersetup{
  pdftitle={GEMS: Geometry-Enhanced Modeling and Sampling for HOI Video Generation},
  pdfauthor={Zhongyi Cai, Zhanbo Huang, Yu Kong}
}

\title{GEMS: Geometry-Enhanced Modeling and Sampling for HOI Video Generation}
\author{
  Zhongyi Cai \qquad Zhanbo Huang \qquad Yu Kong\\[3pt]
  ACTION Lab, Michigan State University\\
  {\small\url{https://zhyczy.github.io/GEMS_web/}}
}

\begin{document}
\twocolumn[{%
    \renewcommand\twocolumn[1][]{#1}%
    \maketitle
    \begin{center}
    \centering
    \captionsetup{type=figure}
    \includegraphics[width=\linewidth]{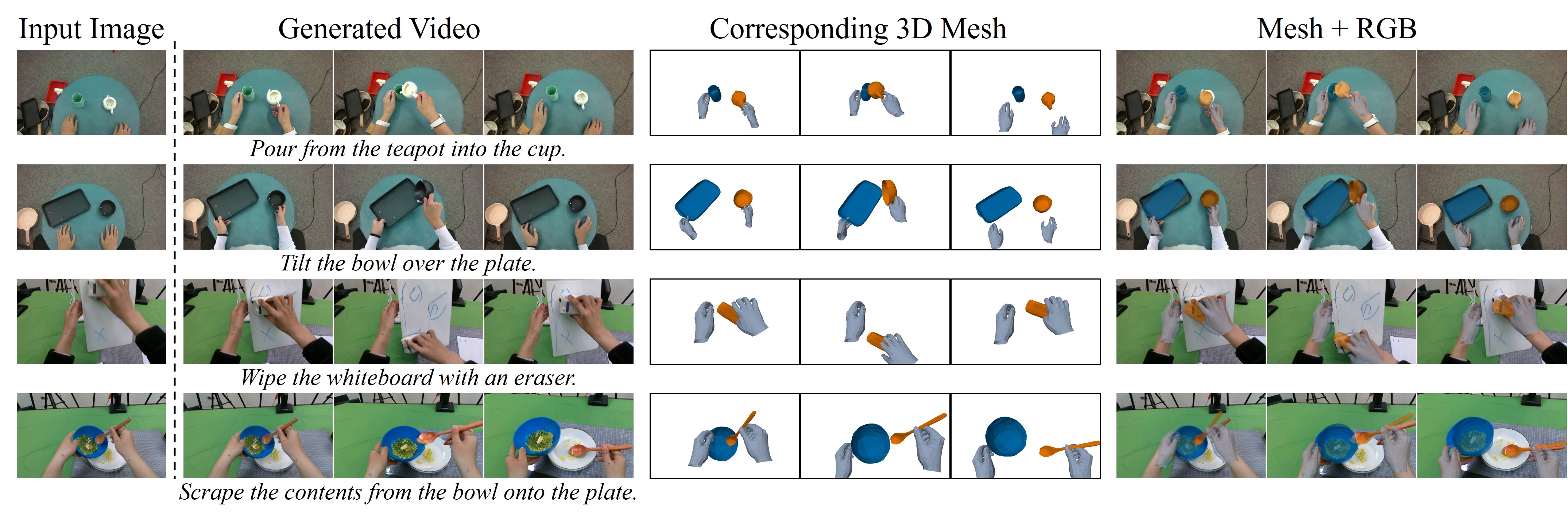}
    \vspace{-10pt}
    \captionsetup{
        width=\textwidth,
    }
    \caption{
        \textbf{Illustration of GEMS.}
        Our method generates hand-object interaction videos while using its learned mapping model to read out synchronized 3D geometry from the RGB latents.
        These readouts enable pixel-geometry consistency constraints during training and early trajectory selection during generation, promoting coherent entity geometry and motion.
        For each example, the columns show, from left to right, the input image, three generated frames, their corresponding 3D meshes, and mesh-RGB overlays.
        The text instruction is shown below the generated frames.
        The overlays illustrate how the generated RGB videos preserve entity shape and maintain coherent motion.
        }
    \label{fig:sequential_settup}
    \end{center}%
}]
\vspace{10pt}

\begin{abstract}
Generating physically plausible hand-object interaction (HOI) videos is important for embodied applications, yet remains challenging when hands and objects undergo sustained contact, motion, and occlusion.
Such interactions call for a holistic understanding of the physical world, with persistent entities whose shape, articulation, and motion remain coherent through contact and occlusion.
However, the RGB latent-space prediction objectives used in existing methods do not explicitly enforce the physical validity of entity shapes and their changes over time.
We bridge this gap with Geometry-Enhanced Modeling and Sampling (GEMS), a method that incorporates explicit geometric constraints into video denoising.
Specifically, we learn an instance-conditioned mapping from video latents to paired masks and structured 3D meshes, enabling explicit geometric assessment during denoising.
The mapping provides geometric supervision during model training and guides early trajectory selection during generation.
This promotes coherent 3D structure in RGB generation and enables geometric assessment of intermediate predictions before RGB decoding.
Extensive experiments on four datasets, covering both seen and unseen domains, validate that GEMS improves physical plausibility in geometry and motion.
A separately trained variant demonstrates our approach’s extensibility to allocentric full-body human-object interactions.
\end{abstract}

\section{Introduction}
Video generation models (VGMs) show increasing ability in generating visually pleasing videos from images and text~\cite{wan21,seedance,sora,jiang2025vace,cosmos3}.
However, visual fidelity does not ensure that the depicted events follow physical principles~\cite{physicsiq,rigidbench,phyground,morpheus}.
This gap is particularly significant for hand-object interaction (HOI), where models must capture physically plausible contact and coordinated motion between hands and objects while maintaining consistent geometry under partial occlusion.
For example, a generated hand may lose its anatomical structure during a grasp, or a rigid object may deform as it is manipulated.
In practice, physically plausible HOI videos can serve as visual simulations of how objects respond to hand actions for world modeling and as manipulation demonstrations for robot learning.

\begin{figure}[t]
 \centering
 \includegraphics[width=\linewidth]{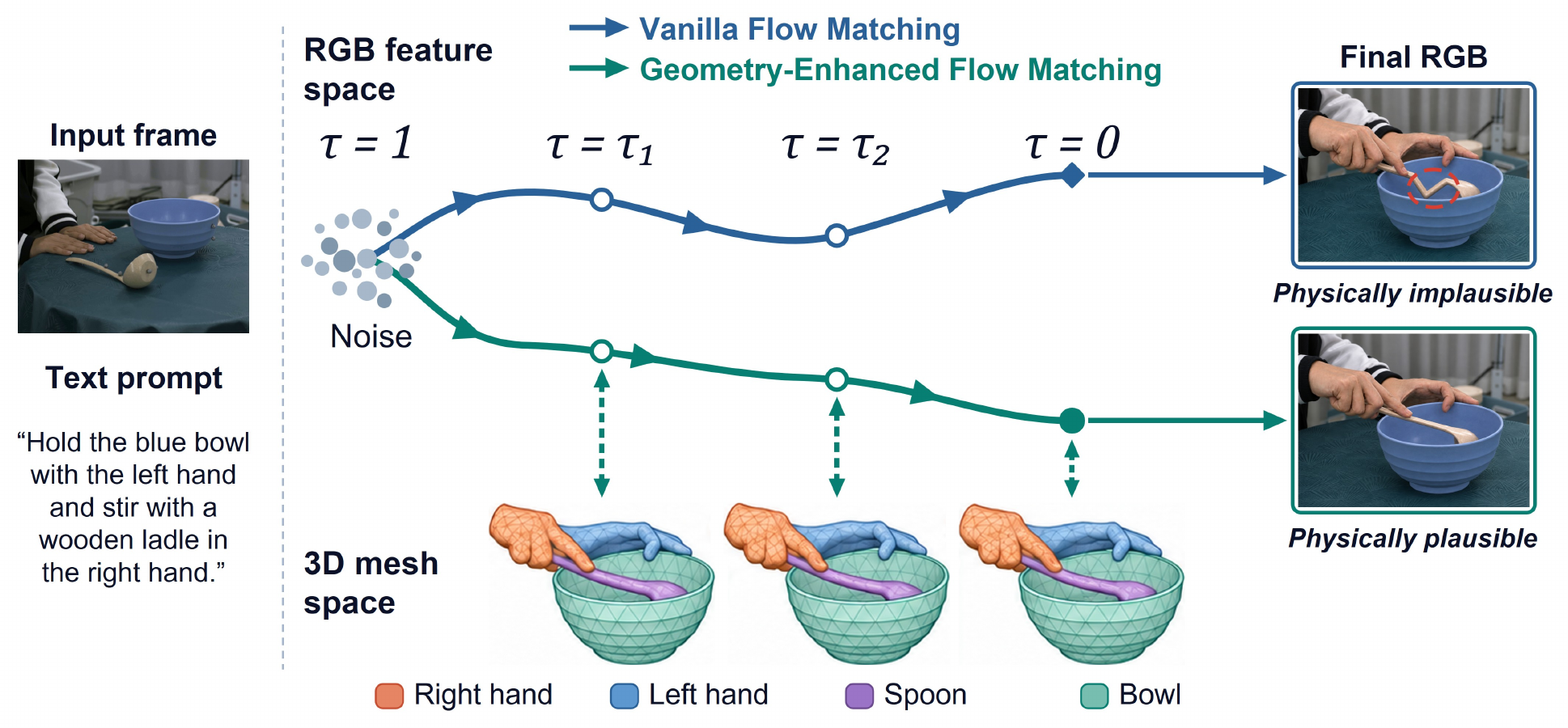}
 \caption{
\textbf{Comparison of vanilla and geometry-enhanced flow matching.}
For illustration, we show how a single frame of the generated video evolves during denoising.
Vanilla flow matching (blue) lacks explicit geometric constraints and can generate physically implausible videos.
Our approach (green) maps RGB latents to 3D meshes, enabling geometric consistency constraints to guide RGB generation toward physically plausible videos.
}
\label{fig:motivation}
\end{figure}
To improve physical plausibility, some prior methods use 3D geometry or physics-informed control signals as additional conditions for video generation~\cite{egohoi,physctrl,hvg3d}.
Others constrain intermediate DiT representations through auxiliary supervision~\cite{matrix,repa,ldo}.
Another line of prior work jointly denoises RGB and auxiliary modalities in modality-specific latent spaces, enabling cross-modal information sharing within the generative model~\cite{udpdiff,zhao2026rynnworld,unityvideo}.
However, these methods do not explicitly assess and constrain instance geometry along the RGB denoising trajectory.
As a result, geometric errors such as distorted hands or deforming rigid objects can persist into the final video.

Our insight is to give evolving RGB predictions an explicit interpretation in terms of persistent foreground entities, supporting a more holistic understanding of their geometry, pose, and motion.
We therefore learn a mapping from RGB latents to corresponding geometric representations of these entities.
As illustrated in Fig.~\ref{fig:motivation}, vanilla flow matching denoises RGB latents without explicit geometric feedback and can produce a deformed object, whereas our geometry-enhanced flow matching uses corresponding geometric readouts along the denoising trajectory to help preserve the object's shape.
Through this mapping, RGB predictions can be explicitly assessed and constrained in geometric space throughout denoising.

We propose Geometry-Enhanced Modeling and Sampling (GEMS), a method for physically plausible HOI video generation that uses a learned instance-conditioned geometric mapping for training supervision and early trajectory selection.
Our mapping exploits and further develops intermediate representations in a truncated pretrained video DiT to predict paired instance masks and structured 3D meshes from RGB latents.
The masks associate each foreground entity with its image support across frames, while the corresponding meshes describe its three-dimensional structure and motion.
This pairing enables geometric assessment of intermediate RGB predictions before video decoding.

With this learned correspondence, we impose geometric supervision and pixel-geometry consistency on RGB denoising during training.
This encourages consistent representations of entity geometry and motion across noise levels.
During generation, we use the same mapping for early trajectory selection based on pixel-geometry consistency.
This enables early rejection of potentially implausible trajectories before the video is fully generated.

Extensive experiments across four datasets show that GEMS generates videos with more consistent geometry and more coherent motion than RGB-only finetuning in both in-domain and out-of-domain settings.
A separately trained variant extends the approach to allocentric full-body human-object interactions.

Our contributions can be summarized as follows:
\begin{itemize}[leftmargin=*,nosep]
\item
We learn an instance-conditioned mapping from RGB video latents to paired masks and structured 3D meshes using a truncated pretrained video backbone, enabling geometric assessment before RGB decoding.
\item
We formulate geometry-constrained RGB training that uses the learned mapping to enforce pixel-geometry consistency across noise levels.
\item
We propose early trajectory selection that assesses predicted geometry and filters out low-consistency candidates before full generation.
\end{itemize}

\section{Related Work}
\noindent\textbf{Video Generation and Physical Plausibility.}
Video diffusion and flow-matching models have achieved strong visual quality~\cite{dit,flowmatching,cogvideox,wan22}.
Existing efforts focus on improving visual fidelity, temporal consistency, and spatial correspondence~\cite{videocrafter2,freeinit,track4gen}.
However, visually pleasing generated videos can still exhibit shape distortion and physically implausible motion~\cite{geovideo,morpheus}.
To address these limitations, methods incorporate physical and structural knowledge through physical priors, motion conditioning, or simulation-based guidance~\cite{wisa,tora,physctrl}.
Research on physical plausibility has primarily focused on rigid-object dynamics~\cite{rigidbench,physgen,morpheus} or human-body motion~\cite{phymotion,thomas2026generative}, leaving physical consistency in complex hand-object interactions (HOI) less explored.
Physically plausible HOI video generation remains challenging, as frequent occlusion and subtle contact make it difficult to preserve entity geometry and identity in generated videos.
These failures can lead to artifacts such as shape distortion, extra or missing entities, and penetration.
We study this challenging problem by incorporating pixel-geometry consistency into generator training and trajectory selection.

\noindent\textbf{Hand-Object Interaction Video Generation.}
Hand-object interaction involves coordinated motion and physical interaction between hands and objects.
Related 3D interaction research combines object geometry with parametric hand or body models, such as MANO~\cite{mano} and SMPL-X~\cite{SMPL_X}, to model entity geometry and motion~\cite{chois,text2hoi}.
Generating physically plausible RGB videos of these interactions remains an open challenge.
Existing HOI generators incorporate hand-motion cues and explicit geometry as conditions, enabling control through hand masks, mesh renders, or point-cloud sequences~\cite{interdyn,egohoi,hvg3d}.
Such sequence-level control signals are not always available during generation.
Related approaches constrain intermediate DiT representations through auxiliary supervision~\cite{matrix,ldo,videorepa,crepa} or jointly generate RGB videos and auxiliary representations, including interaction contours, segmentation, depth, and optical flow~\cite{scar,udpdiff,zhao2026rynnworld,unityvideo}.
However, auxiliary supervision and joint generation alone do not ensure effective use of auxiliary information or consistency between generated videos and auxiliary representations.
Our approach instead reads synchronized instance masks and structured 3D meshes from the generator's estimated clean-video latents, enabling geometric supervision during training and early trajectory selection.

\section{Towards Geometry-Enhanced Generation}
\label{sec:geometry-analysis}
\noindent\textbf{Geometric Information in Pretrained VGMs.}
To understand geometric distortions in videos generated by vanilla flow matching, we ask whether these failures arise from a lack of entity-level geometric information or from the velocity head failing to use information already present in the model.
We therefore explore whether and to what extent pretrained models encode information about entities and their geometry, and where this information is represented.

Specifically, we train instance-conditioned mask and mesh probes using representations from a frozen pretrained Wan2.2-5B~\cite{wan22}.
We compare probing results from intermediate features at different depths and from the predicted clean latent derived from the velocity output.
We also probe a frozen, randomly initialized DiT to examine whether pretraining contributes entity-relevant geometric information.
We use 96 training and 220 test clips from TACO~\cite{taco}.
At evaluation, intermediate features and predicted clean latents are obtained from the same forward pass on noisy video latents, conditioned on the first frame.
We evaluate mask predictions using IoU, hand meshes using MPVPE~\cite{chen2021camera}, and object meshes using symmetric Chamfer-L1 distance~\cite{mescheder2019occupancy}.

\begin{figure}[t]
 \centering
 \includegraphics[width=\linewidth]{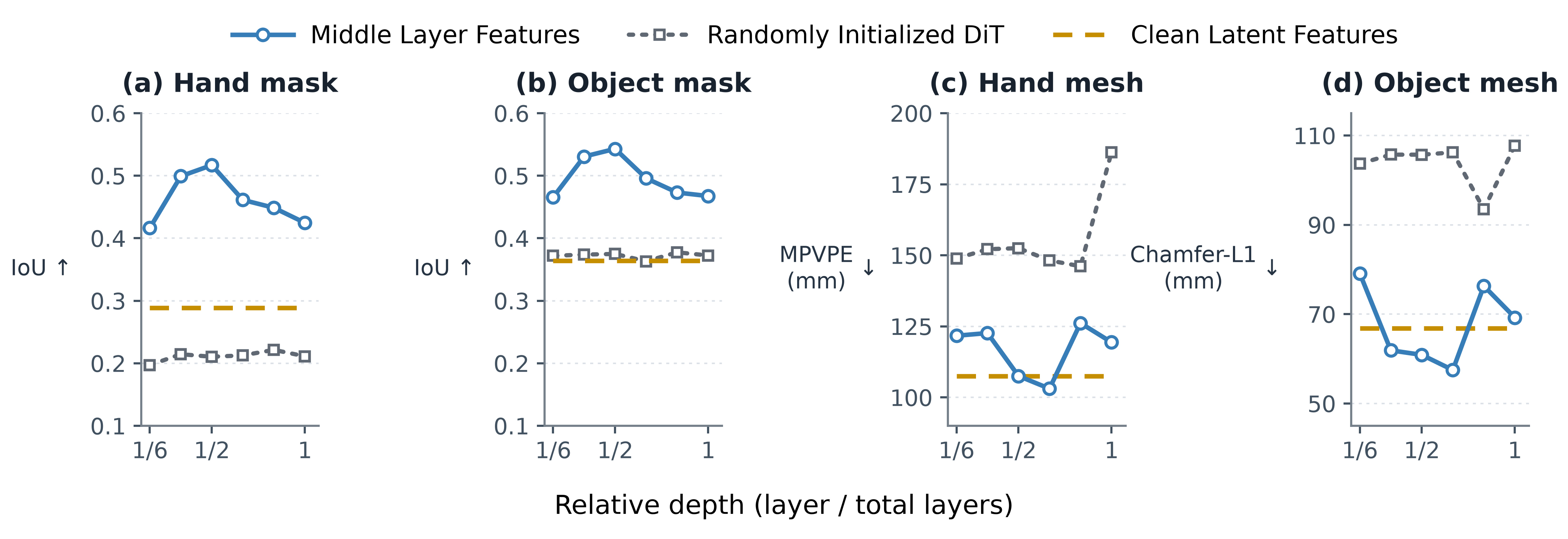}
 \caption{
\textbf{Geometric probing in Wan2.2.}
We compare mask and 3D mesh probing results using pretrained features at different depths (blue), corresponding features from a randomly initialized DiT (gray), and predicted clean latents (yellow).
We observe that the pretrained backbone already encodes entity-relevant information.
Intermediate DiT features can yield better probing performance than final-layer features and predicted clean latents.
}
\label{fig:gem_probing}
\end{figure}

Results in Fig.~\ref{fig:gem_probing} reveal two main observations.
First, pretrained features support more accurate mask and mesh readouts than the random-initialization control, indicating that the backbone already contains entity-level geometric cues before geometry-specific enhancement.
Second, readouts from the best tested intermediate features outperform those from the predicted clean latent, particularly for masks, suggesting that geometric cues are more readily recovered from intermediate representations than from the output estimate.
Similar geometric cues are observed in other pretrained VGMs, with results presented in Appendix~\ref{sec:sup-probing}.

\noindent\textbf{Implications for Geometry Enhancement.}
These findings suggest that pretrained models already contain entity-level geometric information, but its presence alone does not ensure geometrically consistent RGB predictions.
Making these cues explicit for assessing and constraining RGB predictions during denoising is therefore a step toward geometry-enhanced generation.
Their availability at intermediate depths provides a starting point for geometric modeling with a truncated pretrained DiT.
This motivates GEMS, which exploits and further develops these representations to better connect entity-level geometry with RGB generation.

\begin{figure*}[tbp]
 \centering
\includegraphics[width=0.95\textwidth]{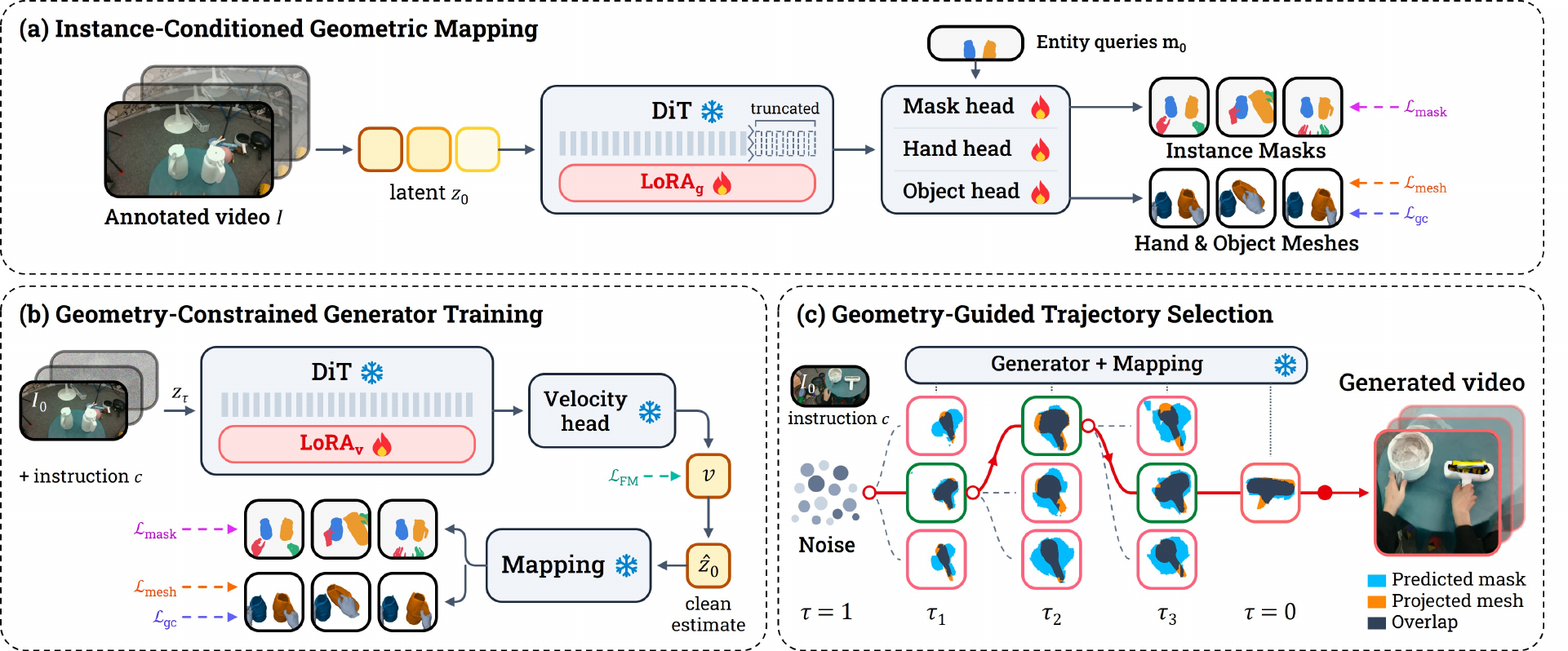}
\caption{\textbf{Overview of GEMS.}
Panel (a) shows the learning of an instance-conditioned geometric mapping.
Panels (b) and (c) illustrate its use for geometry-constrained generator training and geometry-guided trajectory selection, respectively.
 }
 \label{fig:pipeline}
\end{figure*}

\section{Methodology}
\label{sec:method}
\noindent\textbf{Problem Formulation.}
\label{sec:formulation}
In Fig.~\ref{fig:motivation}, we illustrate the difference between geometry-enhanced and vanilla flow matching. Here, we mathematically formulate geometry-enhanced flow matching and present our optimization objective.

Flow matching~\cite{flowmatching} generates a denoising trajectory in video latent space, conditioned on the first RGB frame $I_0$ and text instruction $c$, together denoted by $\omega=(I_0,c)$.
Its discrete Euler update from denoising step $i$ to step $i+1$ is:
\begin{equation}
z_{\tau_{i+1}}
=z_{\tau_i}-(\tau_i-\tau_{i+1})\cdot v_\theta(z_{\tau_i},\tau_i;\omega),
\label{eq:vanilla-flow-direction}
\end{equation}
where $\tau_i$ denotes the flow time at denoising step $i$, $z_{\tau_i}$ is the corresponding noisy video latent, and $v_\theta$ denotes the velocity prediction model parameterized by $\theta$.
However, this RGB latent-space update alone does not guarantee physically plausible entity geometry.
We therefore formulate geometry-enhanced flow matching with a geometric correction $\Delta v_{\tau_i}^{\rm geo}$ that describes the desired change in the denoising velocity:
\begin{equation}
z_{\tau_{i+1}}^{\rm g}=z_{\tau_i}-(\tau_i-\tau_{i+1})\cdot\bigl[v_\theta(z_{\tau_i},\tau_i;\omega)+\Delta v_{\tau_i}^{\rm geo}\bigr],
\label{eq:geometry-enhanced-flow-direction}
\end{equation}
where $z_{\tau_{i+1}}^{\rm g}$ denotes the updated video latent at flow time $\tau_{i+1}$ along the geometry-enhanced trajectory.
We realize this correction by learning new parameters $\theta_{\rm g}$ for the generator $v_{\theta_{\rm g}}$, whose predicted velocity satisfies $v_{\theta_{\rm g}}(z_{\tau_i},\tau_i;\omega)=v_\theta(z_{\tau_i},\tau_i;\omega)+\Delta v_{\tau_i}^{\rm geo}$.
Our training objective is to learn parameters $\theta_{\rm g}$ for a model whose predicted velocities guide denoising trajectories toward physically plausible videos.
During generation, as the model parameters $\theta_{\rm g}$ remain frozen, we aim to select candidate velocity predictions $v_{\theta_{\rm g}}(z_{\tau_i},\tau_i;\omega)$ with higher pixel-geometry consistency to steer the denoising trajectory away from physically implausible outcomes.

\noindent\textbf{Overview.}
To achieve these goals, we introduce Geometry-Enhanced Modeling and Sampling (GEMS).
As illustrated in Fig.~\ref{fig:pipeline}, we learn a mapping model that provides synchronized geometric readouts of RGB predictions, enabling explicit assessment of entity geometry.
The learned mapping provides geometric constraints during generator training and supports early trajectory selection during generation.

\subsection{Instance-Conditioned Geometric Mapping}
\label{sec:geometric-mapping}
To assess and constrain entity geometry in RGB predictions across noise levels, we learn a mapping model $J_\phi$ with trainable parameters $\phi$ from video latents to explicit geometric representations for training supervision and trajectory selection.
Building on the findings in Sec.~\ref{sec:geometry-analysis}, $J_\phi$ uses a truncated pretrained DiT from Wan2.2~\cite{wan22} with instance-conditioned mask, hand, and object mesh prediction heads to retrieve entity geometry for each frame.
Its paired instance masks and structured 3D meshes are synchronized with the RGB video: masks encode pixel-level instance identity, while meshes describe entity shape, pose, and motion.

Learning this mapping differs from flow matching in both its inputs and optimization objectives.
With the clean RGB video latent $z_0$ and sampled Gaussian noise $\epsilon\sim\mathcal N(0,I)$, flow matching uses the noisy video latent $z_\tau=(1-\tau)z_0+\tau\epsilon$ at flow time $\tau$ as input.
To recover clean video latents, the model learns to predict the target velocity $v=\epsilon-z_0$ by minimizing the flow-matching loss function:
\begin{equation}
\mathcal L_{\rm FM}
=\bigl\|v_\theta(z_\tau,\tau;\omega)-v\bigr\|_2^2.
\label{eq:fm-loss}
\end{equation}
In comparison, our geometric assessment targets the clean-video estimates implied by the generator's predicted velocities across noise levels.
We therefore train $J_\phi$ on clean real-video latents $z_0$, conditioned on first-frame entity queries $m_0$, to predict entity geometry $\hat G=(\hat M,\hat V)$, and subsequently apply it to the generator's clean-video estimates.
Here, $\hat M$ and $\hat V$ denote predicted per-instance mask and 3D mesh sequences, respectively.
The mapping learns to match the corresponding real entity geometry $G=(M,V)$ by minimizing the geometric loss function:
\begin{equation}
\mathcal L_{\rm map}=\mathcal L_{\rm geo}\bigl(J_\phi(z_0;m_0),G\bigr).
\label{eq:mapping-learning}
\end{equation}
With this objective, we train the mapping independently and then freeze its parameters to provide a reliable geometric reference for generator training and trajectory selection during generation.
We implement this separation using independent LoRA~\cite{lora} adapters for generation and geometric mapping while sharing frozen pretrained base weights.
Our experiments demonstrate the benefit of this separation.

Specifically, the geometric loss combines mask supervision, mesh supervision, and pixel-geometry consistency:
$\mathcal L_{\rm geo}=\mathcal L_{\rm mask}+\mathcal L_{\rm mesh}+\mathcal L_{\rm gc}.$
The mask term supervises per-instance segmentation against the reference masks $M$, while the mesh term supervises hand and object shape and pose against the reference meshes $V$.
To facilitate the more challenging task of mesh prediction, we propose a pixel-geometry consistency loss function $\mathcal L_{\rm gc}$ that uses ground-truth masks to provide additional supervision on visible mesh projections.
Let $\hat S=\Pi_{K}^{\rm vis}(\hat V)$ denote the projected instance masks obtained by jointly rendering the predicted meshes with camera intrinsics $K$, accounting for occlusion between entities.
We denote the corresponding 2D projections of visible mesh vertices by $\hat P$ and define:
\begin{equation}
\mathcal L_{\rm gc}
=\ell_{\rm Dice}(\hat S,M)+\lambda\cdot\ell_{\rm dist}(\hat P,M),
\label{eq:pixel-geometry-consistency}
\end{equation}
where $\ell_{\rm Dice}$ penalizes disagreement between the projected and reference masks, $\ell_{\rm dist}$ penalizes projected points outside the reference masks, and $\lambda$ is a predefined weight.
Details of the loss terms are provided in Appendix~\ref{sec:sup-geometry-loss}.

\subsection{Geometry-Constrained Generator Training}
\label{sec:geometry-training}
We use the learned mapping to make entity geometry part of generator training.
As shown in Eq.~\ref{eq:fm-loss}, flow matching alone penalizes velocity errors in RGB latent space, without explicitly assessing the geometry of the implied clean video.
By supervising these clean-video estimates across noise levels, we encourage the generator to recover coherent entity geometry from both lightly and heavily corrupted inputs.

Specifically, based on Eq.~\ref{eq:vanilla-flow-direction}, at a sampled flow time $\tau$, the generator's predicted velocity yields a clean-video estimate:
\begin{equation}
\hat z_0=z_\tau-\tau\cdot v_{\theta_{\rm g}}(z_\tau,\tau;\omega).
\label{eq:clean-video-estimate}
\end{equation}
We keep the mapping model $J_\phi$ frozen and supervise its geometric readout $J_\phi(\hat z_0;m_0)$ against the corresponding real entity geometry $G$.
The generator training objective combines flow matching loss with geometric supervision:
\begin{equation}
\mathcal L_{\rm gen}
=\mathcal L_{\rm FM}
+\mathcal L_{\rm geo}\bigl(J_\phi(\hat z_0;m_0),G\bigr).
\label{eq:generator-training}
\end{equation}
Geometric gradients propagate through the mapping and clean-video estimate to the generator's trainable DiT parameters, while $J_\phi$ remains a fixed geometric reference model.
This encourages the generator to preserve entity geometry through its learned velocity field, without requiring geometry as an input condition.
The generator itself retains its RGB velocity-prediction task, avoiding the additional inference cost of jointly predicting masks and meshes.

\begin{figure*}[t]
\centering
\includegraphics[width=\textwidth]{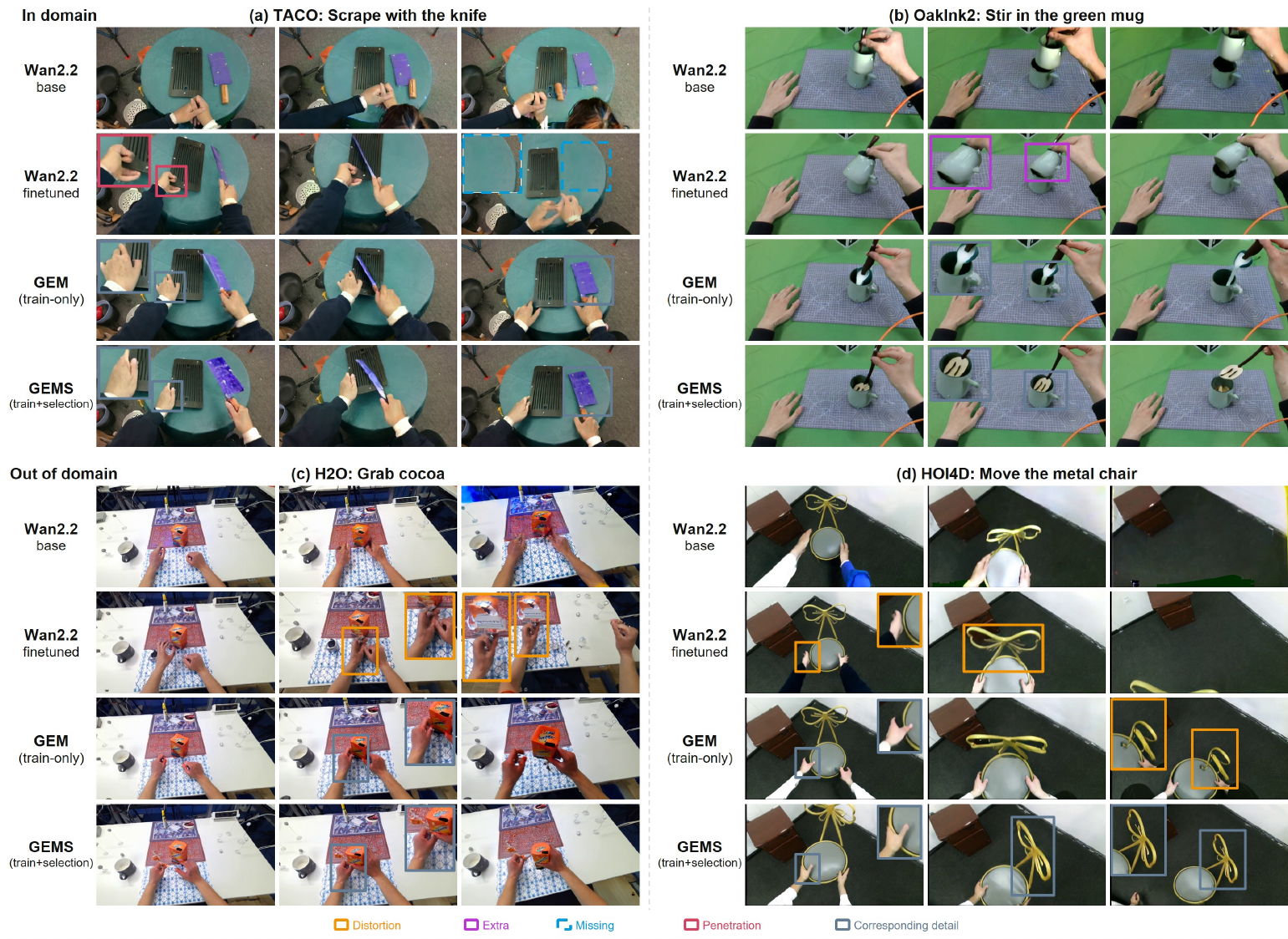}
\caption{
\textbf{Qualitative comparison of RGB generation.}
We compare Wan2.2-based methods on in-domain datasets TACO (a) and OakInk2 (b) and out-of-domain datasets H2O (c) and HOI4D (d).
Colored boxes highlight shape distortion, extra or missing entities, and penetration artifacts.
Gray boxes mark corresponding regions in our results.
These examples show more stable hand and object geometry after geometry-constrained training, with trajectory selection further reducing physically implausible artifacts.
}
\label{fig:rgb-comparison}
\end{figure*}

\subsection{Geometry-Guided Trajectory Selection}
\label{sec:trajectory-selection}
Although synchronized geometric supervision encourages a more holistic understanding of entities beyond pixel-level appearance, denoising trajectories may still lead to geometrically implausible videos during generation.
With $\theta_{\rm g}$ and $\phi$ frozen, different candidate noisy states can produce different velocity predictions $v_{\theta_{\rm g}}(z_{\tau_i},\tau_i;\omega)$, leading to different denoising trajectories.
We therefore use the trained mapping to assess pixel-geometry consistency for both hands and objects in candidate clean-video estimates at early denoising steps.
The predicted mask sequences describe entity shape and motion in image space, while the predicted meshes provide a structured 3D representation of the same entities.
Agreement between the projected meshes and predicted masks therefore provides a criterion for assessing geometric plausibility and selecting candidates without future ground-truth geometry.

Specifically, at a selected early denoising step $i$, the standard denoising update produces $z_{\tau_{i+1}}^{(0)}$, which we include as a candidate.
We generate $B$ additional candidates by adding fresh noise to the current clean-video estimate $\hat z_0$:
\begin{equation}
z_{\tau_{i+1}}^{(b)}
=(1-\tau_{i+1})\hat z_0+\tau_{i+1}\epsilon^{(b)},
\label{eq:trajectory-proposals}
\end{equation}
where $\epsilon^{(b)}\sim\mathcal N(0,I)$ are independent noise samples and $b\in\{1,\ldots,B\}$ indexes the additional candidates.
Each candidate is evaluated through its own clean-video estimate, from which the frozen mapping predicts instance masks $\hat M^{(b)}$ and meshes $\hat V^{(b)}$.
We jointly render the predicted hand and object meshes and align the center of each projected instance mask with that of its corresponding predicted mask.
Let $\bar R_{k,t}^{(b)}$ denote the aligned projected mask of hand or object instance $k$ at frame $t$.
The pixel-geometry discrepancy is:
\begin{equation}
d_{k,t}^{(b)}
=1-\operatorname{IoU}\bigl(\hat M_{k,t}^{(b)},\bar R_{k,t}^{(b)}\bigr).
\label{eq:candidate-consistency}
\end{equation}
We rank candidates based on pixel-geometry consistency for both hands and objects and continue denoising from the best-ranked noisy state, as illustrated in Fig.~\ref{fig:pipeline}(c).
This helps steer generation toward more physically plausible videos.
Details of the scoring and sampling are provided in Appendix~\ref{sec:sup-trajectory-selection}.

\begin{table*}[t]
\centering
\caption{
Evaluation results for HOI video generation on TACO and OakInk2 (in domain) and H2O and HOI4D (out of domain).
}
\label{tab:rgb-generation}
\footnotesize\setlength{\tabcolsep}{3pt}
\resizebox{0.9\textwidth}{!}{%
\begin{tabular}{@{}lccccccccccccc@{}}
\toprule
 & \multicolumn{4}{c}{Geometry} & \multicolumn{3}{c}{Dynamics} & \multicolumn{3}{c}{Failures / Counts} & \multicolumn{3}{c}{Video Quality} \\
\cmidrule(lr){2-5}\cmidrule(lr){6-8}\cmidrule(lr){9-11}\cmidrule(l){12-14}
Model & H-ERR$\downarrow$ & H-DEF$\downarrow$ & O-ERR$\downarrow$ & O-DEF$\downarrow$ & H-TRAJ$\downarrow$ & H-VEL$\downarrow$ & O-VEL$\downarrow$ & DIS$\downarrow$ & STA$\downarrow$ & CNT-E$\downarrow$ & I2V-S$\uparrow$ & AQ$\uparrow$ & IQ$\uparrow$ \\
\midrule
\multicolumn{14}{@{}l}{\textit{In-domain: TACO}} \\
Wan2.2-5B & 0.669 & 0.547 & 0.339 & 0.333 & 0.606 & 0.575 & 0.475 & 0.420 & 0.359 & 0.444 & 0.898 & 0.402 & 0.650 \\
CogVideoX-5B & 0.654 & 0.660 & 0.363 & 0.337 & 0.626 & 0.694 & 0.529 & 0.377 & 0.249 & 0.391 & 0.927 & 0.404 & 0.637 \\
LTX-Video-13B & 0.637 & 0.563 & 0.205 & 0.162 & 0.604 & 0.581 & 0.376 & 0.267 & 0.285 & 0.402 & 0.947 & 0.419 & 0.670 \\
Wan2.2-5B finetuned & 0.539 & 0.487 & 0.194 & 0.175 & 0.420 & 0.518 & 0.295 & 0.102 & 0.019 & 0.309 & 0.946 & 0.428 & 0.704 \\
\textbf{GEM} & 0.504 & 0.431 & 0.182 & \textbf{0.150} & \textbf{0.363} & 0.452 & 0.260 & 0.044 & \textbf{0.017} & 0.265 & 0.953 & 0.428 & 0.714 \\
\textbf{GEMS} & \textbf{0.496} & \textbf{0.411} & \textbf{0.159} & 0.154 & 0.368 & \textbf{0.432} & \textbf{0.252} & \textbf{0.041} & 0.021 & \textbf{0.256} & \textbf{0.958} & \textbf{0.429} & \textbf{0.715} \\
\midrule
\multicolumn{14}{@{}l}{\textit{In-domain: OakInk2}} \\
Wan2.2-5B & 0.456 & 0.362 & 0.272 & 0.259 & 0.560 & 0.475 & 0.512 & 0.199 & \textbf{0.096} & 0.310 & 0.934 & 0.383 & 0.671 \\
CogVideoX-5B & 0.423 & 0.359 & 0.250 & 0.224 & 0.521 & 0.454 & 0.512 & 0.176 & 0.242 & 0.278 & 0.964 & 0.385 & 0.633 \\
LTX-Video-13B & 0.472 & 0.424 & 0.261 & 0.232 & 0.576 & 0.514 & 0.540 & 0.248 & 0.153 & 0.382 & 0.947 & 0.401 & 0.682 \\
Wan2.2-5B finetuned & 0.373 & 0.267 & 0.225 & 0.205 & 0.492 & 0.371 & 0.453 & 0.105 & 0.108 & 0.273 & 0.970 & 0.414 & 0.703 \\
\textbf{GEM} & 0.302 & 0.202 & 0.174 & 0.159 & 0.409 & 0.289 & 0.396 & 0.034 & 0.108 & 0.230 & 0.973 & \textbf{0.417} & \textbf{0.721} \\
\textbf{GEMS} & \textbf{0.286} & \textbf{0.186} & \textbf{0.166} & \textbf{0.145} & \textbf{0.395} & \textbf{0.270} & \textbf{0.391} & \textbf{0.021} & 0.117 & \textbf{0.223} & \textbf{0.975} & 0.414 & \textbf{0.721} \\
\midrule
\multicolumn{14}{@{}l}{\textit{Out-of-domain: H2O}} \\
Wan2.2-5B & 0.463 & 0.442 & 0.340 & 0.221 & 0.512 & 0.433 & 0.494 & 0.109 & 0.023 & 0.251 & 0.932 & 0.405 & 0.612 \\
CogVideoX-5B & 0.483 & 0.483 & 0.361 & 0.258 & 0.525 & 0.445 & 0.486 & 0.132 & 0.070 & 0.203 & 0.968 & 0.420 & 0.582 \\
LTX-Video-13B & 0.503 & 0.477 & 0.309 & 0.217 & 0.585 & 0.482 & 0.445 & 0.140 & \textbf{0.000} & 0.234 & 0.952 & 0.396 & 0.594 \\
Wan2.2-5B finetuned & 0.465 & 0.406 & 0.351 & 0.240 & 0.568 & 0.373 & 0.511 & 0.178 & 0.016 & 0.262 & 0.965 & 0.411 & 0.665 \\
\textbf{GEM} & \textbf{0.373} & 0.320 & 0.290 & 0.176 & \textbf{0.407} & 0.298 & 0.406 & 0.062 & 0.016 & \textbf{0.159} & 0.971 & 0.421 & 0.682 \\
\textbf{GEMS} & 0.379 & \textbf{0.317} & \textbf{0.275} & \textbf{0.130} & 0.463 & \textbf{0.293} & \textbf{0.338} & \textbf{0.008} & 0.039 & 0.173 & \textbf{0.977} & \textbf{0.428} & \textbf{0.683} \\
\midrule
\multicolumn{14}{@{}l}{\textit{Out-of-domain: HOI4D}} \\
Wan2.2-5B & 0.680 & 0.792 & 0.533 & 0.746 & 0.802 & 0.783 & 0.617 & 0.374 & 0.068 & 0.434 & 0.882 & 0.375 & 0.529 \\
CogVideoX-5B & 0.688 & 0.775 & 0.472 & 0.573 & 0.787 & 0.782 & 0.354 & 0.344 & 0.063 & 0.458 & 0.944 & 0.410 & 0.596 \\
LTX-Video-13B & 0.563 & 0.598 & 0.356 & 0.515 & 0.565 & 0.604 & 0.336 & 0.219 & 0.019 & 0.362 & 0.922 & 0.419 & 0.623 \\
Wan2.2-5B finetuned & 0.559 & 0.690 & 0.297 & 0.551 & 0.691 & 0.681 & 0.467 & 0.175 & \textbf{0.014} & 0.312 & 0.935 & 0.420 & 0.598 \\
\textbf{GEM} & 0.510 & 0.546 & 0.276 & 0.530 & 0.549 & 0.543 & 0.341 & 0.128 & \textbf{0.014} & \textbf{0.304} & 0.946 & 0.425 & \textbf{0.651} \\
\textbf{GEMS} & \textbf{0.506} & \textbf{0.539} & \textbf{0.264} & \textbf{0.512} & \textbf{0.543} & \textbf{0.528} & \textbf{0.331} & \textbf{0.082} & 0.016 & 0.313 & \textbf{0.947} & \textbf{0.427} & 0.647 \\
\bottomrule
\end{tabular}
}
\end{table*}

\section{Experiments}
\label{sec:experiments}
\noindent\textbf{Setup.}
We evaluate HOI video generation on egocentric videos with hand and object mesh annotations.
We train on TACO~\cite{taco} and OakInk2~\cite{Oakink2}, using held-out clips for in-domain evaluation.
For out-of-domain evaluation, we use H2O~\cite{h2o} and HOI4D~\cite{hoi4d}, whose object categories have limited overlap with those in training.
Pretrained baselines include Wan2.2-5B~\cite{wan22}, CogVideoX-5B~\cite{cogvideox}, and LTX-Video-13B~\cite{hacohen2024ltx}.
Our models build on Wan2.2-5B.
GEM uses geometry-constrained training with standard sampling, while GEMS adds geometry-guided trajectory selection.
Together with an RGB-only finetuned baseline on the same backbone, they form an ablation of geometric training and trajectory selection.
Implementation details are in Appendix~\ref{sec:sup-implementation}.

\noindent\textbf{Evaluation Metrics.}
We assess shape stability and motion dynamics, two key aspects of physical plausibility in HOI videos.
External reconstruction models encode priors learned from real data, motivating the use of coherent reconstruction as a proxy for physical plausibility.
We therefore reconstruct instance masks and 3D hand/object geometry from generated RGB videos using an external pipeline independent of our learned mapping.
The pipeline uses SAM 3.1~\cite{sam3} for masks, HaMeR~\cite{hamer} for hands, and SAM 3D~\cite{sam3d} for objects.
We assess the recovered geometry and motion using ground-truth annotations from real reference videos.
We report hand/object reconstruction error (H-ERR/O-ERR) and deformation (H-DEF/O-DEF) scores.
ERR reflects deviations from reference geometry, while DEF captures temporal inconsistencies in hand bone lengths and object shape.
Motion scores include hand trajectory (H-TRAJ) and hand/object velocity (H-VEL/O-VEL).
We also report disappearance (DIS), insufficient motion (STA), and instance-count error (CNT-E) to assess entity persistence, motion activity, and count consistency.
Lower values are better for all these metrics.
In addition, to evaluate general video quality, we use selected metrics from the widely used VBench~\cite{vbench,2025vbench,vbench++}: image-to-video subject consistency (I2V-S), aesthetic quality (AQ), and imaging quality (IQ).
Metric details are provided in Appendix~\ref{sec:sup-evaluation-metrics}.

\noindent\textbf{Comparative and Ablation Results.}
We provide qualitative comparisons in Fig.~\ref{fig:rgb-comparison} and quantitative results on physical plausibility and general video quality across four datasets in Table~\ref{tab:rgb-generation}.
GEM consistently outperforms pretrained baselines and RGB-only finetuning on nearly all geometry, motion, and video-quality metrics across both in-domain and out-of-domain datasets; \eg, on TACO, GEM reduces the H-DEF score by 11.5\% relative to RGB-only finetuning.
Geometry-guided trajectory selection further improves most geometry and motion scores; \eg, GEMS reduces the O-DEF score by 26.1\% relative to GEM on H2O.
These results support the complementary benefits of geometry-constrained training and trajectory selection.
Geometric supervision encourages a more holistic understanding of entity geometry and motion, while trajectory selection helps steer generation away from potentially implausible denoising trajectories.
Together, these components improve entity geometry and motion while also enhancing visual quality.
As shown in Fig.~\ref{fig:rgb-comparison}, qualitative examples from all four datasets illustrate how our methods reduce artifacts such as shape distortion, extra or missing entities, and penetration.
More results are in Appendix~\ref{sec:sup-benchmarks}.

\begin{table}[ht]
\centering
\caption{
Geometric mapping quality on clean latents of real held-out OakInk2 and H2O videos.
Ours denotes our mapping model.
}
\label{tab:geometric-mapping-quality}
\begingroup
\def\GeomTableScale{1.0} %
\setlength{\tabcolsep}{2pt}
\renewcommand{\arraystretch}{1.12}
\scriptsize
\resizebox{\GeomTableScale\columnwidth}{!}{%
\begin{tabular}{@{}lcccccccc@{}}
\toprule
& \multicolumn{2}{c}{\shortstack{Hand mask\\IoU$\uparrow$}}
& \multicolumn{2}{c}{\shortstack{Object mask\\IoU$\uparrow$}}
& \multicolumn{2}{c}{\shortstack{Hand PA-MPJPE\\(mm)$\downarrow$}}
& \multicolumn{2}{c}{\shortstack{Object CD\\(mm)$\downarrow$}} \\
\cmidrule(lr){2-3}\cmidrule(lr){4-5}
\cmidrule(lr){6-7}\cmidrule(l){8-9}
Dataset & Ours & SAM 3.1 & Ours & SAM 3.1
& Ours & HaMeR & Ours & SAM 3D \\
\midrule
OakInk2 & \textbf{0.793} & 0.636
& 0.574 & \textbf{0.592}
& 9.29 & \textbf{8.92}
& \textbf{4.46} & 8.39 \\
\midrule
H2O & 0.664 & \textbf{0.772}
& 0.506 & \textbf{0.728}
& 12.30 & \textbf{8.94}
& 21.70 & \textbf{12.00} \\
\bottomrule
\end{tabular}%
}
\endgroup
\end{table}
\noindent\textbf{Geometric Mapping Quality.}
To assess the capability of our geometric mapping model $J_\phi$, we evaluate $J_\phi$ on clean latents of real held-out videos from OakInk2 (in domain) and H2O (out of domain).
We compare against the external reconstruction models used in our video evaluation pipeline.
We assess mask and mesh quality, using IoU for masks, Procrustes-aligned MPJPE (PA-MPJPE) for hands, and similarity-aligned Chamfer distance (CD) for objects.
As shown in Table~\ref{tab:geometric-mapping-quality}, our mapping achieves competitive geometric readout quality on OakInk2, with better hand segmentation and object shape recovery than the pretrained external estimators.
These results support its use as a geometric reference for in-domain objects.
On H2O, the external estimators perform better on all four metrics, indicating limited generalization under domain shift, particularly for object geometry.
Nevertheless, GEMS still improves several geometry and motion metrics over GEM on H2O in Table~\ref{tab:rgb-generation}.
This suggests that pixel-geometry consistency can provide useful guidance for trajectory selection even when the mapping is less accurate than specialized external reconstruction models.

\begin{table}[ht]
\centering
\caption{
Evaluation of jointly trained and separately trained (GEM) generators on OakInk2 (in domain) and H2O (out of domain).
}
\label{tab:ablation-joint}
\footnotesize\setlength{\tabcolsep}{3pt}
\resizebox{0.95\columnwidth}{!}{%
\begin{tabular}{@{}lcccccc@{}}
\toprule
& \multicolumn{4}{c}{Geometry} & \multicolumn{2}{c}{Dynamics} \\
\cmidrule(lr){2-5}\cmidrule(l){6-7}
Training & H-ERR$\downarrow$ & H-DEF$\downarrow$ & O-ERR$\downarrow$ & O-DEF$\downarrow$ & H-VEL$\downarrow$ & O-VEL$\downarrow$ \\
\midrule
\multicolumn{7}{@{}l}{\textit{OakInk2}} \\
Joint & 0.355 & 0.260 & 0.214 & 0.194 & 0.353 & 0.451 \\
GEM (separate) & \textbf{0.302} & \textbf{0.202} & \textbf{0.174} & \textbf{0.159} & \textbf{0.289} & \textbf{0.396} \\
\midrule
\multicolumn{7}{@{}l}{\textit{H2O}} \\
Joint & 0.473 & 0.412 & 0.460 & 0.250 & 0.382 & 0.514 \\
GEM (separate) & \textbf{0.373} & \textbf{0.320} & \textbf{0.290} & \textbf{0.176} & \textbf{0.298} & \textbf{0.406} \\
\bottomrule
\end{tabular}}
\end{table}
\noindent\textbf{Separating Mapping and Generation Training.}
We compare joint training with our separate training strategy (GEM), which learns the geometric mapping independently and then freezes it for generator training.
We train the model in a joint manner under the same experimental protocol and evaluate both models on in-domain OakInk2 and out-of-domain H2O clips.
As shown in Table~\ref{tab:ablation-joint}, joint training degrades performance across all six geometry and motion metrics on both datasets;
\eg, relative to GEM, it increases H-DEF by 28.7\% on OakInk2 and O-ERR by 58.6\% on H2O.
These results support the separation described in Sec.~\ref{sec:geometric-mapping}, indicating that an independently learned, frozen mapping provides more effective geometric supervision for generator training.

\begin{table}[ht]
\centering
\setlength{\abovecaptionskip}{3pt}
\setlength{\belowcaptionskip}{3pt}
\caption{
Effect of $\mathcal L_{\rm gc}$ on video generation and geometric mapping on TACO.
}
\label{tab:ablation-lgc}
\begingroup
\footnotesize
\setlength{\tabcolsep}{3pt}
\renewcommand{\arraystretch}{1.0}
\resizebox{0.8\columnwidth}{!}{%
\begin{tabular}{@{}cc*{6}{c}@{}}
\toprule
\multicolumn{8}{@{}l}{\textit{(a) Video generation}} \\
\multicolumn{2}{c}{$\mathcal L_{\rm gc}$}
& \multicolumn{4}{c}{Geometry}
& \multicolumn{2}{c}{Dynamics} \\
\cmidrule(lr){1-2}\cmidrule(lr){3-6}\cmidrule(l){7-8}
Mapping Model& Generator
& H-ERR$\downarrow$ & H-DEF$\downarrow$
& O-ERR$\downarrow$ & O-DEF$\downarrow$
& H-VEL$\downarrow$ & O-VEL$\downarrow$ \\
\midrule
$\checkmark$ & $\checkmark$
& \textbf{0.504} & \textbf{0.431} & \textbf{0.182}
& \textbf{0.150} & \textbf{0.452} & \textbf{0.260} \\
$\checkmark$ & $\times$
& 0.533 & 0.456 & 0.204 & 0.189 & 0.484 & 0.294 \\
$\times$ & $\checkmark$
& 0.507 & 0.435 & 0.212 & 0.206 & 0.466 & 0.278 \\
$\times$ & $\times$
& 0.544 & 0.487 & 0.230 & 0.222 & 0.521 & 0.305 \\
\midrule
\multicolumn{8}{@{}l}{\textit{(b) Geometric mapping}} \\
\multicolumn{2}{c}{$\mathcal L_{\rm gc}$}
& \multicolumn{2}{c}{\shortstack{Hand projection\\Dice$\uparrow$}}
& \multicolumn{2}{c}{\shortstack{Hand root error\\(mm)$\downarrow$}}
& \multicolumn{2}{c}{\shortstack{Object center error\\(mm)$\downarrow$}} \\
\cmidrule(lr){1-2}\cmidrule(lr){3-4}\cmidrule(lr){5-6}\cmidrule(l){7-8}
\multicolumn{2}{c}{$\checkmark$}
& \multicolumn{2}{c}{\textbf{0.792}}
& \multicolumn{2}{c}{\textbf{20.6}}
& \multicolumn{2}{c}{\textbf{26.3}} \\
\multicolumn{2}{c}{$\times$}
& \multicolumn{2}{c}{0.721}
& \multicolumn{2}{c}{22.4}
& \multicolumn{2}{c}{28.3} \\
\bottomrule
\end{tabular}%
}
\endgroup
\end{table}
\noindent\textbf{Pixel-geometry Consistency.}
\label{sec:ablation-lgc}
We ablate $\mathcal L_{\rm gc}$ in mapping and generator training.
Table~\ref{tab:ablation-lgc}(a) shows that using it on both models achieves the best generation results; removing it from either model degrades performance, with the worst results when both omit it.
We further evaluate the mapping model on held-out real TACO videos in Table~\ref{tab:ablation-lgc}(b).
With $\mathcal L_{\rm gc}$, hand projection Dice improves by 9.8\%, while hand root and object center errors decrease by 8.0\% and 7.1\%, respectively.
Together, these results support its benefits for pixel-geometry alignment and 3D localization in the mapping, as well as geometric supervision of video generation.

\begin{figure}[ht]
 \centering
\includegraphics[width=1.0\columnwidth]{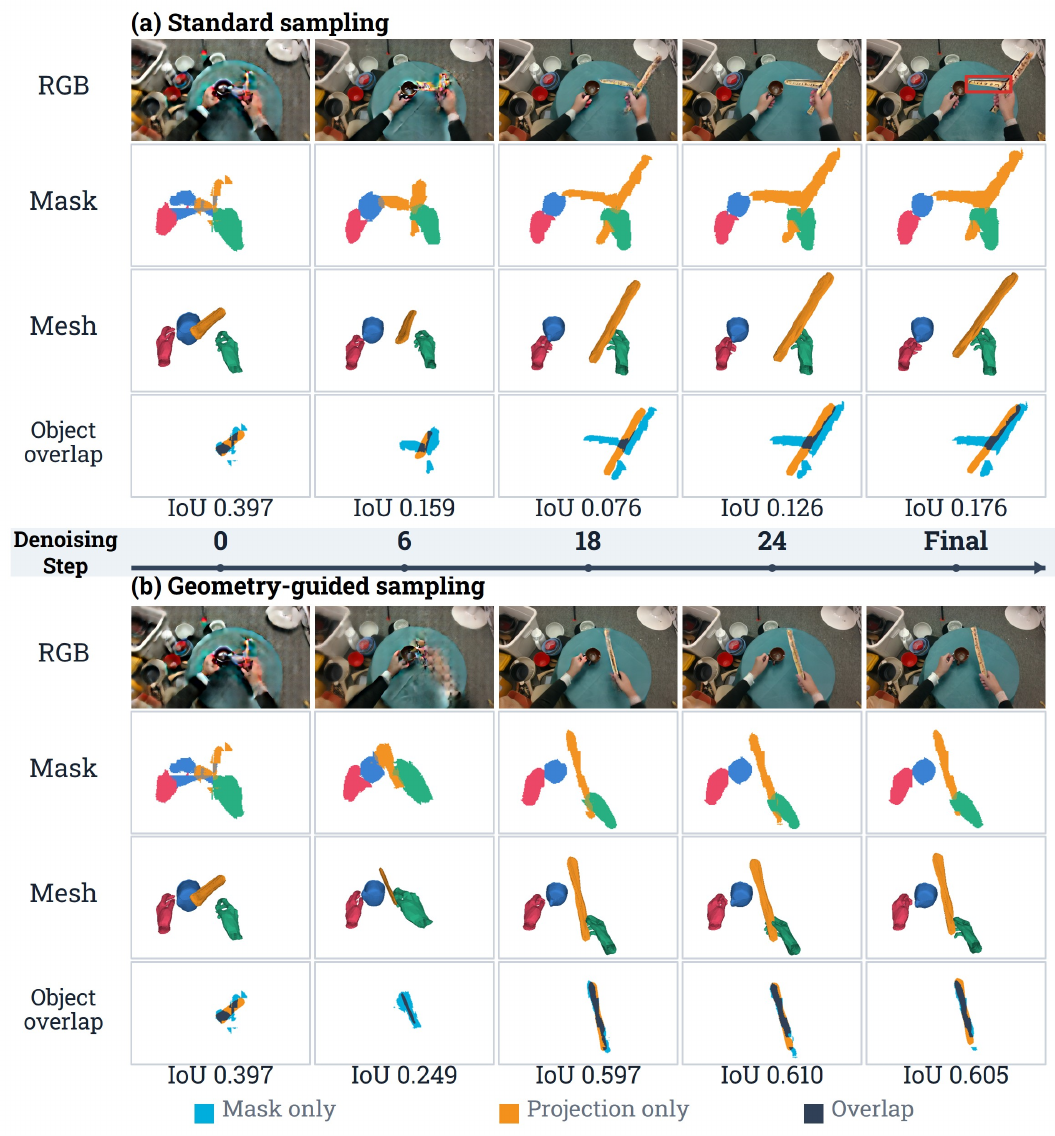}
 \caption{
We compare RGB predictions from (a) standard and (b) geometry-guided sampling, alongside masks and meshes read by our mapping model from each step's estimated clean latent.
For clarity, object overlap and IoU are visualized for only one object.
Our sampling achieves higher mask-mesh IoU and preserves the ruler's shape in the final RGB video.
 }
 \label{fig:trajectory-selection}
\end{figure}
\noindent\textbf{Trajectory Selection Analysis and Visualization.}
We use a concrete example from TACO to illustrate how trajectory selection works.
In Fig.~\ref{fig:trajectory-selection}, under standard sampling, which follows the vanilla flow-matching denoising process, the generator exhibits mask-mesh disagreement at intermediate steps and ultimately produces a spurious ruler branch.
GEMS uses pixel-geometry consistency to distinguish candidate states, selecting a more coherent trajectory that preserves the ruler's shape.
This illustrates the trajectory steering described in our problem formulation and Fig.~\ref{fig:motivation}.

\begin{figure}[htbp]
\centering
\includegraphics[width=\columnwidth]{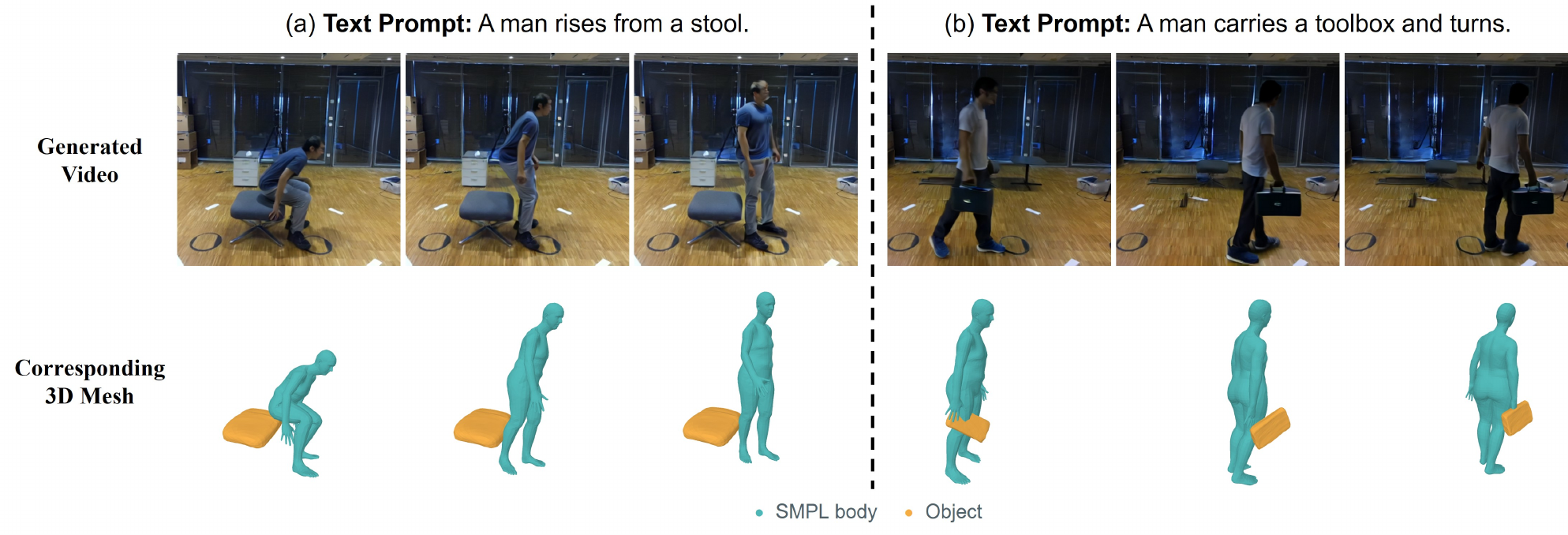}
\caption{
Full-body human-object interaction video generation and synchronized 3D readouts.
}
\label{fig:intercap-smpl-extension}
\end{figure}

\noindent\textbf{Full-body Extension.}
\label{sec:fullbody-extension}
Our method GEMS is extensible.
Beyond hand and object meshes, the latent mapping can be adapted to predict other modalities, such as depth and optical flow, depending on the desired constraints.
Here, we explore an extension to allocentric full-body interactions using mesh representations.
We replace the hand prediction head in GEMS with an SMPL-based human body head~\cite{smpl} and train a separate variant on InterCap~\cite{intercap}.
Figure~\ref{fig:intercap-smpl-extension} shows two generated examples and their synchronized geometric readouts, illustrating the framework's applicability beyond hand-object interactions.
More results are in Appendix~\ref{sec:sup-smpl-extension}.

\section{Conclusion}
We proposed Geometry-Enhanced Modeling and Sampling (GEMS) for physically plausible hand-object interaction video generation.
By mapping RGB latents to synchronized instance masks and structured 3D meshes, GEMS enables explicit geometric assessment during denoising.
Geometry-constrained training promotes a more holistic understanding of entity geometry in the generator, while geometry-guided trajectory selection filters out geometrically implausible trajectories before the video is fully generated.
Experiments across four datasets demonstrate the effectiveness of these components in improving entity geometry, motion coherence, and visual quality.
SMPL-based examples further illustrate our method's extensibility.
Building on pixel-geometry consistency, future work will explore contact-force and affordance constraints for better physical plausibility.

\onecolumn
\begingroup
\small
\setlength{\emergencystretch}{1em}
\addtolength{\columnsep}{-2pt}
\begin{multicols}{2}
\bibliographystyle{ieeenat_fullname}
\bibliography{main}
\end{multicols}
\endgroup

\clearpage
\appendix
\twocolumn[{%
\begin{minipage}{\textwidth}
\centering
{\Large\bfseries \thetitle\par}
\vspace{6pt}
{\Large Supplementary Material\par}
\vspace{12pt}
\captionsetup{type=table}
\centering
\caption{
Evaluation results for HOI video generation on TACO and OakInk2 (in domain) and H2O and HOI4D (out of domain).
For each metric within each dataset, bold indicates the best value and underlining the second best.}
\label{tab:sup-baselines}
\footnotesize
\setlength{\tabcolsep}{3pt}
\resizebox{\linewidth}{!}{%
\begin{tabular}{@{}lccccccccccccc@{}}
\toprule
 & \multicolumn{4}{c}{Geometry}
 & \multicolumn{3}{c}{Dynamics}
 & \multicolumn{3}{c}{Failures / Counts}
 & \multicolumn{3}{c}{Video Quality} \\
\cmidrule(lr){2-5}\cmidrule(lr){6-8}\cmidrule(lr){9-11}\cmidrule(l){12-14}
Model
 & H-ERR$\downarrow$ & H-DEF$\downarrow$ & O-ERR$\downarrow$ & O-DEF$\downarrow$
 & H-TRAJ$\downarrow$ & H-VEL$\downarrow$ & O-VEL$\downarrow$
 & DIS$\downarrow$ & STA$\downarrow$ & CNT-E$\downarrow$
 & I2V-S$\uparrow$ & AQ$\uparrow$ & IQ$\uparrow$ \\
\midrule
\multicolumn{14}{@{}l}{\textit{In-domain: TACO}} \\
Wan2.2-5B finetuned & 0.539 & 0.487 & 0.194 & 0.175 & 0.420 & 0.518 & 0.295 & 0.102 & 0.019 & 0.309 & 0.946 & \underline{0.428} & 0.704 \\
MATRIX & 0.533 & 0.469 & 0.205 & 0.193 & 0.396 & 0.504 & 0.284 & 0.062 & \underline{0.017} & 0.268 & 0.949 & 0.424 & \textbf{0.719} \\
SCAR & 0.534 & 0.474 & 0.192 & 0.169 & 0.398 & 0.492 & 0.296 & 0.100 & 0.028 & 0.290 & 0.947 & 0.425 & 0.693 \\
VideoREPA & 0.556 & 0.511 & 0.200 & 0.187 & 0.450 & 0.538 & 0.295 & 0.095 & \textbf{0.015} & 0.295 & 0.942 & 0.424 & 0.703 \\
GEM & \underline{0.504} & \underline{0.431} & \underline{0.182} & \textbf{0.150} & \textbf{0.363} & \underline{0.452} & \underline{0.260} & \underline{0.044} & \underline{0.017} & \underline{0.265} & \underline{0.953} & \underline{0.428} & 0.714 \\
GEMS & \textbf{0.496} & \textbf{0.411} & \textbf{0.159} & \underline{0.154} & \underline{0.368} & \textbf{0.432} & \textbf{0.252} & \textbf{0.041} & 0.021 & \textbf{0.256} & \textbf{0.958} & \textbf{0.429} & \underline{0.715} \\
\midrule
\multicolumn{14}{@{}l}{\textit{In-domain: OakInk2}} \\
Wan2.2-5B finetuned & 0.373 & 0.267 & 0.225 & 0.205 & 0.492 & 0.371 & 0.453 & 0.105 & 0.108 & 0.273 & 0.970 & \underline{0.414} & 0.703 \\
MATRIX & 0.371 & 0.271 & 0.212 & 0.185 & 0.483 & 0.375 & 0.426 & 0.080 & \textbf{0.090} & 0.239 & 0.970 & 0.407 & \textbf{0.722} \\
SCAR & 0.350 & 0.244 & 0.209 & 0.189 & 0.447 & 0.336 & 0.415 & 0.056 & 0.142 & 0.276 & \underline{0.973} & 0.406 & 0.706 \\
VideoREPA & 0.372 & 0.279 & 0.220 & 0.215 & 0.494 & 0.371 & 0.424 & 0.069 & \underline{0.099} & 0.273 & 0.970 & 0.412 & 0.706 \\
GEM & \underline{0.302} & \underline{0.202} & \underline{0.174} & \underline{0.159} & \underline{0.409} & \underline{0.289} & \underline{0.396} & \underline{0.034} & 0.108 & \underline{0.230} & \underline{0.973} & \textbf{0.417} & \underline{0.721} \\
GEMS & \textbf{0.286} & \textbf{0.186} & \textbf{0.166} & \textbf{0.145} & \textbf{0.395} & \textbf{0.270} & \textbf{0.391} & \textbf{0.021} & 0.117 & \textbf{0.223} & \textbf{0.975} & \underline{0.414} & \underline{0.721} \\
\midrule
\multicolumn{14}{@{}l}{\textit{Out-of-domain: H2O}} \\
Wan2.2-5B finetuned & 0.465 & 0.406 & 0.351 & 0.240 & 0.568 & 0.373 & 0.511 & 0.178 & \underline{0.016} & 0.262 & 0.965 & 0.411 & 0.665 \\
MATRIX & 0.448 & 0.430 & \underline{0.283} & 0.186 & 0.517 & 0.392 & 0.443 & 0.101 & \textbf{0.008} & 0.210 & \underline{0.975} & \underline{0.421} & \textbf{0.684} \\
SCAR & 0.500 & 0.409 & 0.383 & 0.273 & 0.498 & 0.373 & 0.465 & \underline{0.054} & 0.031 & 0.212 & 0.967 & 0.412 & 0.663 \\
VideoREPA & 0.445 & 0.412 & 0.317 & \underline{0.174} & 0.519 & 0.366 & 0.472 & 0.109 & \textbf{0.008} & 0.207 & 0.968 & 0.420 & 0.671 \\
GEM & \textbf{0.373} & \underline{0.320} & 0.290 & 0.176 & \textbf{0.407} & \underline{0.298} & \underline{0.406} & 0.062 & \underline{0.016} & \textbf{0.159} & 0.971 & \underline{0.421} & 0.682 \\
GEMS & \underline{0.379} & \textbf{0.317} & \textbf{0.275} & \textbf{0.130} & \underline{0.463} & \textbf{0.293} & \textbf{0.338} & \textbf{0.008} & 0.039 & \underline{0.173} & \textbf{0.977} & \textbf{0.428} & \underline{0.683} \\
\midrule
\multicolumn{14}{@{}l}{\textit{Out-of-domain: HOI4D}} \\
Wan2.2-5B finetuned & 0.559 & 0.690 & 0.297 & 0.551 & 0.691 & 0.681 & 0.467 & 0.175 & \underline{0.014} & 0.312 & 0.935 & 0.420 & 0.598 \\
MATRIX & 0.529 & 0.647 & 0.296 & 0.585 & 0.629 & 0.640 & 0.421 & 0.126 & \textbf{0.008} & \underline{0.299} & \textbf{0.949} & \textbf{0.429} & \textbf{0.657} \\
SCAR & 0.530 & 0.641 & \textbf{0.233} & \textbf{0.484} & 0.683 & 0.618 & 0.350 & \underline{0.101} & 0.016 & \textbf{0.283} & \underline{0.947} & 0.419 & 0.618 \\
VideoREPA & 0.584 & 0.680 & 0.284 & 0.576 & 0.685 & 0.679 & 0.465 & 0.115 & \underline{0.014} & 0.326 & 0.937 & 0.424 & 0.609 \\
GEM & \underline{0.510} & \underline{0.546} & 0.276 & 0.530 & \underline{0.549} & \underline{0.543} & \underline{0.341} & 0.128 & \underline{0.014} & 0.304 & 0.946 & 0.425 & \underline{0.651} \\
GEMS & \textbf{0.506} & \textbf{0.539} & \underline{0.264} & \underline{0.512} & \textbf{0.543} & \textbf{0.528} & \textbf{0.331} & \textbf{0.082} & 0.016 & 0.313 & \underline{0.947} & \underline{0.427} & 0.647 \\
\bottomrule
\end{tabular}%
}
\par\vspace{12pt}
\end{minipage}
}]
\section{More Experimental Results on Benchmark Datasets}
\label{sec:sup-benchmarks}
In this section, we extend the main paper's evaluation of physically plausible hand-object interaction (HOI) video generation by comparing GEM and GEMS with three additional recent baselines.
These methods represent two related approaches.
MATRIX~\cite{matrix} and VideoREPA~\cite{videorepa} both supervise intermediate DiT features, but use different alignment targets.
MATRIX uses instance mask tracks, while VideoREPA uses features from a pretrained video foundation model to improve physical plausibility.
SCAR~\cite{scar} uses modality-specific tokens to jointly denoise RGB video and an auxiliary representation of hand-object structure and contact.
For a controlled comparison, we reimplement all three baselines on the Wan2.2-5B~\cite{wan22} backbone used by GEM and GEMS.
We use the same training clips, learning rate, and number of generator updates across methods.
For MATRIX, we choose the Wan2.2 layers whose relative depths most closely match those of the supervised layers in the original backbone.
For SCAR, we render the auxiliary training targets from annotated hand and object meshes. At test time, SCAR generates the auxiliary representation from noise.
We condition all methods on the same first frame for each clip and evaluate their outputs using the same protocol.

\noindent\textbf{In-domain Results.}
As shown in Table~\ref{tab:sup-baselines}, GEM outperforms all three additional baselines on most in-domain metrics, with lower error rates on all seven measures of geometry and dynamics.
On OakInk2~\cite{Oakink2}, for example, the hand deformation error rate (H-DEF) falls from 0.244 for SCAR to 0.202 for GEM, a 17.2\% reduction.
GEM also achieves competitive or better video quality on both datasets.
Adding trajectory selection further improves several metrics, with the object reconstruction error rate (O-ERR) on TACO~\cite{taco} falling from 0.182 for GEM to 0.159 for GEMS, a 12.6\% reduction.
VideoREPA~\cite{videorepa} and MATRIX~\cite{matrix} constrain intermediate DiT representations, while SCAR~\cite{scar} jointly generates RGB video and image-space maps of contours, depth, and contact.
Neither approach explicitly requires each entity's 3D geometry to remain recoverable as the generator updates its predicted clean latent during denoising.
GEM directly supervises the instance masks and 3D meshes read from that latent, so errors in the recovered geometry provide a training signal for the RGB generator.
GEMS additionally favors denoising trajectories in which each instance's predicted mask agrees with its projected mesh.
Together, GEM and GEMS achieve state-of-the-art results for in-domain HOI video generation.

\noindent\textbf{Out-of-domain Results.}
On the much more challenging out-of-domain test sets H2O~\cite{h2o} and HOI4D~\cite{hoi4d}, our methods still show superior performance, with either GEM or GEMS ranking first in most comparisons and second in nearly all others, as exhibited in Table~\ref{tab:sup-baselines}.

Out-of-domain evaluation introduces unseen objects and actions.
To show how much the H2O and HOI4D test objects differ from the OakInk2 objects used to train the geometric mapping, we report appearance similarity and relative scale.
To measure appearance similarity, we represent each object by averaging DINOv2~\cite{dinov2} features over its valid masked crops from real video frames.
For each test object, we compute the maximum cosine similarity between its feature vector and those of the training objects, then average these scores across clips.
Relative scale is the median annotated object scale in the test set divided by the corresponding training median.

As shown in Table~\ref{tab:sup-object-gap}, test and training objects are similar in appearance and scale on both in-domain datasets.
Appearance similarity to the training objects is substantially lower on both H2O and HOI4D.
Despite this shift, GEMS achieves the lowest object reconstruction and deformation error rates (O-ERR and O-DEF) on H2O.
On HOI4D, the median scale of the test chairs is $3.5\times$ the OakInk2 training median.
This larger shift in object scale helps explain the drop in relative performance reported in Table~\ref{tab:sup-baselines}, where GEMS ranks second only to SCAR on both metrics.
This pattern suggests that our method generalizes across changes in appearance but is more sensitive to unfamiliar object shapes at larger scales.
Overall, our methods perform at or near the state of the art in geometry, dynamics, and video quality on both in-domain and out-of-domain benchmarks.

\begin{figure*}[tp]
    \centering
    \includegraphics[
        width=\textwidth,
        height=0.96\textheight,
        keepaspectratio
    ]{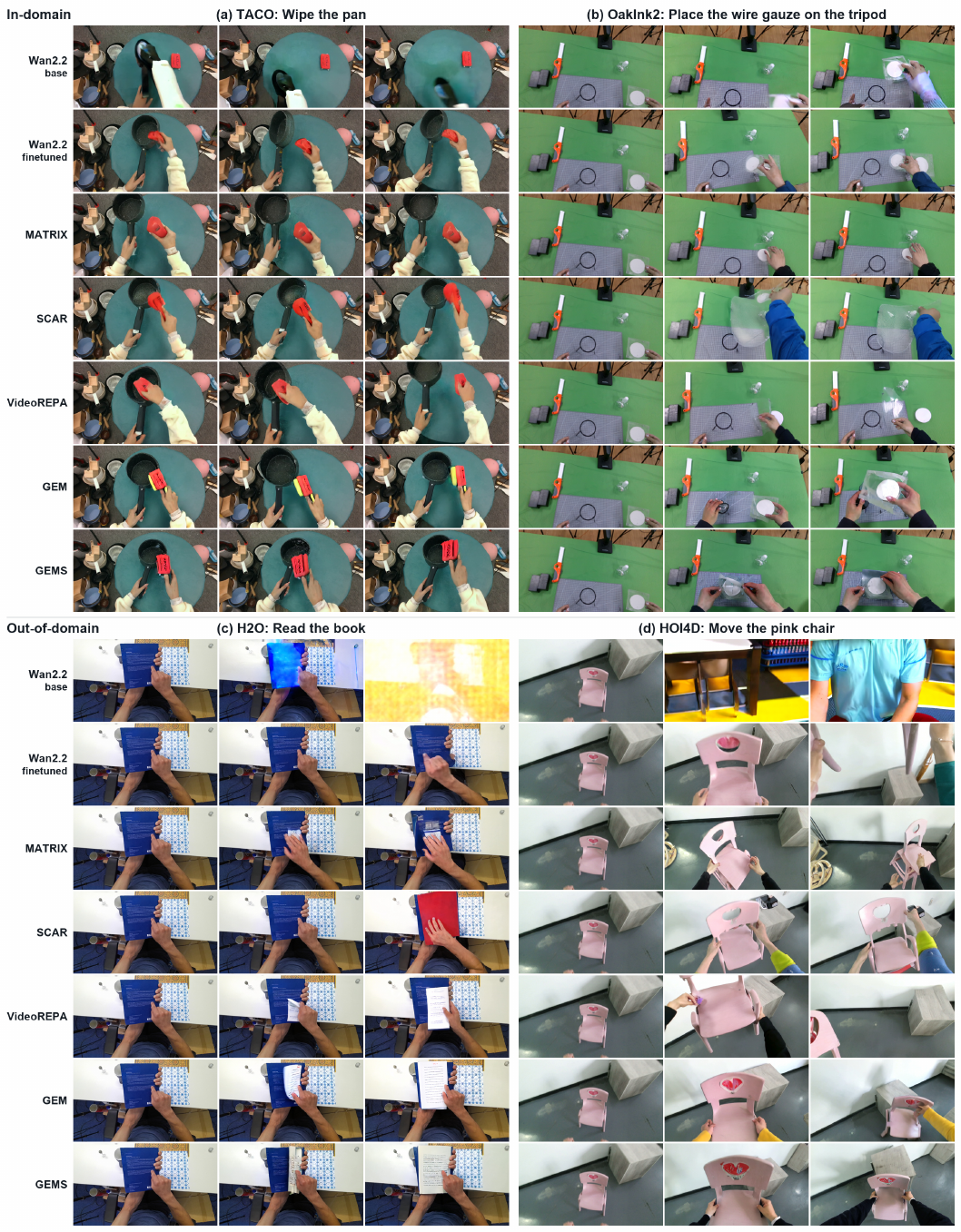}
    \caption{
    \textbf{Qualitative comparisons across the four HOI benchmarks I.}
    }
    \label{fig:sup-benchmark-qual-1}
\end{figure*}

\begin{figure*}[tp]
    \centering
    \includegraphics[
        width=\textwidth,
        height=0.96\textheight,
        keepaspectratio
    ]{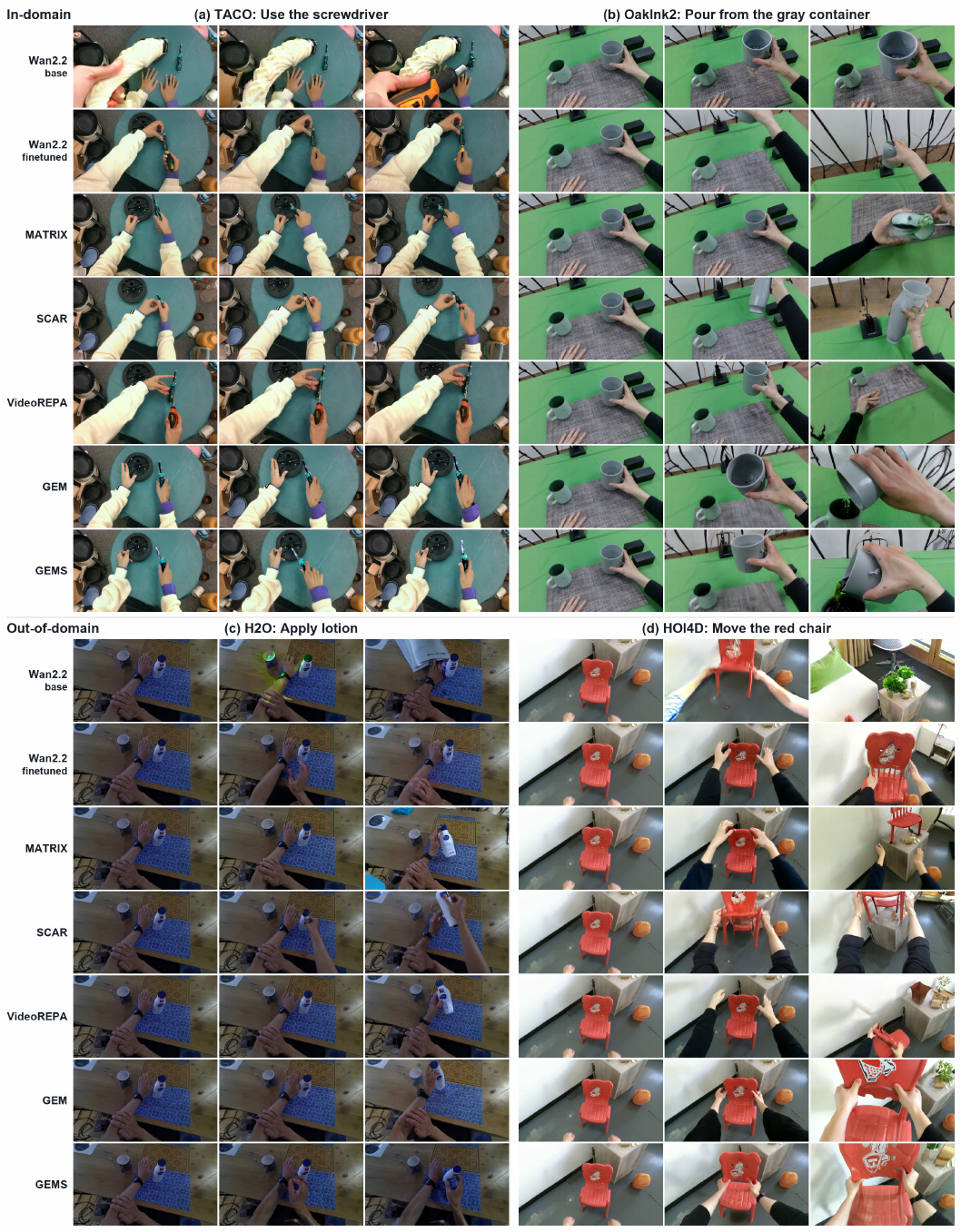}
    \caption{
    \textbf{Qualitative comparisons across the four HOI benchmarks II.}
    }
    \label{fig:sup-benchmark-qual-2}
\end{figure*}

\noindent\textbf{Qualitative Results.}
We present further qualitative comparisons of GEM and GEMS with the Wan2.2-based baselines from the main paper and the three additional baselines in Figs.~\ref{fig:sup-benchmark-qual-1} and~\ref{fig:sup-benchmark-qual-2}.
In these clips, our methods produce more physically plausible interactions, with more stable hand and object shapes and more natural hand poses.
They also exhibit fewer cases of object disappearance, spurious objects, and hand-object penetration.
For example, in Fig.~\ref{fig:sup-benchmark-qual-1}(b), GEMS keeps the white center attached to the wire gauze as it is lifted, while VideoREPA leaves the center on the table.
In Fig.~\ref{fig:sup-benchmark-qual-2}(c), GEMS shows two hands as the lotion bottle is lifted, while SCAR introduces a third hand.
These visualizations further demonstrate the effectiveness of our methods in generating physically plausible HOI videos.

\begin{table}[ht]
\centering
\caption{Object similarity between test and training sets.}
\label{tab:sup-object-gap}
\small\setlength{\tabcolsep}{3pt}
\begin{tabular}{@{}llcc@{}}
\toprule
Test set & Train set & \shortstack{Appearance\\similarity} & \shortstack{Scale\\ratio} \\
\midrule
TACO    & TACO    & 0.916 & $1.0\times$ \\
OakInk2 & OakInk2 & 0.833 & $1.0\times$ \\
H2O     & OakInk2 & 0.479 & $1.4\times$ \\
HOI4D   & OakInk2 & 0.357 & $3.5\times$ \\
\bottomrule
\end{tabular}
\end{table}

\section{Additional Experiments and Analyses}
\label{sec:sup-analyses}
\subsection{Ablation on Geometry-Guided Trajectory Selection}
\label{sec:random-selection-control}
In Sec.~\ref{sec:trajectory-selection}, we use pixel-geometry consistency to select among candidate denoising trajectories.
Fig.~\ref{fig:trajectory-selection} illustrates this choice in an example clip, where the trajectory with better pixel-geometry agreement preserves the shape of a ruler.
Here, we test whether this criterion yields lower geometry and dynamics error rates than random selection and how its effect varies with generator training.
We evaluate pretrained Wan2.2-5B, its RGB-only finetuned counterpart, and our geometry-constrained generator GEM on the same held-out TACO clips used for in-domain evaluation.
For each generator, we compare standard sampling, uniform random selection, and geometry-guided selection.
To isolate the effect of the selection rule, the random and guided variants use the same conditioning inputs, initial noise, sampling schedule, and noise draws for candidate generation.
At each selection step, both variants retain the standard solver update and generate four re-noised proposals.
The random control chooses uniformly among the five candidates, while the guided variant chooses the candidate ranked highest by pixel-geometry consistency.
We use the same frozen geometric mapping and ranking rule for all three generators.
Our geometry and dynamics metrics assess shape stability and motion in the generated HOI videos, two aspects of physical plausibility.

\begin{table}[t]
\centering
\caption{
\textbf{Standard sampling, random selection, and geometry-guided selection on TACO.}
We compare pretrained Wan2.2-5B (Zero-shot), its RGB-only finetuned variant (RGB finetuned), and our geometry-constrained variant (GEM).
Guided selection with GEM yields GEMS.
}
\label{tab:random-selection-control}
\footnotesize
\setlength{\tabcolsep}{2pt}
\renewcommand{\arraystretch}{1.08}
\resizebox{\columnwidth}{!}{%
\begin{tabular}{@{}l*{7}{c}@{}}
\toprule
 & \multicolumn{4}{c}{Geometry} & \multicolumn{3}{c}{Dynamics} \\
\cmidrule(lr){2-5}\cmidrule(l){6-8}
Sampling & H-ERR$\downarrow$ & H-DEF$\downarrow$ & O-ERR$\downarrow$ & O-DEF$\downarrow$
         & H-TRAJ$\downarrow$ & H-VEL$\downarrow$ & O-VEL$\downarrow$ \\
\midrule
\multicolumn{8}{@{}l}{\textit{Zero-shot}} \\
Standard & 0.669 & 0.547 & 0.339 & 0.333 & 0.606 & 0.575 & 0.475 \\
Random   & 0.694 & 0.576 & 0.389 & 0.387 & 0.640 & 0.603 & 0.489 \\
Guided   & \textbf{0.659} & \textbf{0.523} & \textbf{0.332} & \textbf{0.322}
         & \textbf{0.587} & \textbf{0.551} & \textbf{0.445} \\
\midrule
\multicolumn{8}{@{}l}{\textit{RGB finetuned}} \\
Standard & 0.539 & 0.487 & 0.194 & 0.175 & 0.420 & 0.518 & 0.295 \\
Random   & 0.512 & 0.477 & 0.199 & 0.170 & 0.409 & 0.495 & 0.275 \\
Guided   & \textbf{0.510} & \textbf{0.458} & \textbf{0.164} & \textbf{0.142}
         & \textbf{0.400} & \textbf{0.474} & \textbf{0.265} \\
\midrule
\multicolumn{8}{@{}l}{\textit{GEM}} \\
Standard & 0.504 & 0.431 & 0.182 & \textbf{0.150} & 0.363 & 0.452 & 0.260 \\
Random   & 0.499 & \textbf{0.403} & 0.175 & 0.152
         & \textbf{0.353} & \textbf{0.415} & 0.256 \\
Guided   & \textbf{0.496} & 0.411 & \textbf{0.159} & 0.154
         & 0.368 & 0.432 & \textbf{0.252} \\
\bottomrule
\end{tabular}%
}
\end{table}

\noindent\textbf{Empirical Results.}
As shown in Table~\ref{tab:random-selection-control}, geometry-guided selection yields lower mean error rates than both standard sampling and random selection on all seven metrics for the zero-shot and RGB-only finetuned generators.
With the same frozen mapping and selection rule, the advantage over random selection is largest on the zero-shot generator, where choosing candidates at random worsens all seven metrics relative to standard sampling.
Even after RGB-only finetuning, when random selection itself improves six of the seven metrics over standard sampling, geometric guidance yields further gains on all seven, including O-ERR, which random selection slightly worsens (0.194 to 0.199) and guided selection lowers to 0.164.
As for GEM, its geometry-constrained training already encourages it to account for the geometry of individual hands and objects, which explains why the three sampling strategies perform similarly on most metrics.
Even so, geometry-guided selection lowers O-ERR to 0.159, compared with 0.182 for standard sampling and 0.175 for random selection, making object shape accuracy the clearest additional gain for GEM.
These results show that the same geometry-guided selection strategy benefits generators with different baseline capabilities, from the zero-shot generator to our geometry-constrained generator GEM.

\subsection{SMPL Extension}
\label{sec:sup-smpl-extension}
In Sec.~\ref{sec:experiments}, we demonstrate full-body human-object interaction video generation with synchronized 3D readouts.
Here, we report a separate experiment on InterCap~\cite{intercap} in which we incorporate SMPL~\cite{smpl} body geometry alongside the existing MANO hand model and object representation.
We compare generation methods using quantitative metrics of body and object geometry and dynamics, and illustrate the differences with additional qualitative examples.

We add an SMPL body readout for pose, root translation, and shape, while retaining the hand and object branches.
Training includes body parameter and mesh-mask supervision.
We alternate training steps between 2,523 InterCap windows and 1,856 TACO clips, giving the two datasets equal sampling frequency.
We train the geometric mapping and the generator for 20,000 updates each.
The RGB-only finetuned Wan2.2 baseline uses the same mixed data and the same number of generator updates.
We evaluate on 40 windows from held-out subjects, each containing 49 frames at $672\times384$ resolution and 16 fps.
All methods receive the same first RGB frame and interaction description.
GEMS uses the GEM generator and the hand and object consistency criteria from the main paper.

\begin{table}[t]
\centering
\caption{\textbf{Geometry and dynamics evaluation on InterCap.}}
\label{tab:rgb-generation-intercap}
\footnotesize
\setlength{\tabcolsep}{2pt}
\resizebox{\linewidth}{!}{%
\begin{tabular}{@{}lcccccc@{}}
\toprule
 & \multicolumn{4}{c}{Geometry} & \multicolumn{2}{c}{Dynamics} \\
\cmidrule(lr){2-5}\cmidrule(l){6-7}
Model
  & B-ERR$\downarrow$ & B-DEF$\downarrow$
  & O-ERR$\downarrow$ & O-DEF$\downarrow$
  & B-TRAJ$\downarrow$ & O-VEL$\downarrow$ \\
\midrule
Wan2.2-5B
  & 0.891 & 0.102 & 0.425 & 0.448 & 0.729 & 0.634 \\
CogVideoX-5B
  & 0.840 & 0.152 & 0.340 & 0.350 & 0.608 & 0.592 \\
LTX-Video-13B
  & 0.792 & 0.134 & 0.325 & 0.340 & 0.450 & 0.461 \\
\shortstack[l]{Wan2.2-5B\\finetuned}
  & 0.783 & 0.122 & 0.256 & 0.252 & 0.497 & 0.420 \\
\textbf{GEM}
  & \textbf{0.756} & 0.106 & 0.227 & 0.208 & 0.413 & \textbf{0.374} \\
\textbf{GEMS}
  & 0.781 & \textbf{0.099} & \textbf{0.219} & \textbf{0.196}
  & \textbf{0.350} & 0.386 \\
\bottomrule
\end{tabular}%
}
\end{table}

\noindent\textbf{Empirical Results.}
We extend the external evaluation pipeline with GVHMR~\cite{shen2024gvhmr} for body reconstruction and replace the corresponding hand metrics with B-ERR, B-DEF, and B-TRAJ.
B-ERR and B-TRAJ assess aligned joint accuracy and unaligned joint trajectories over 22 body joints, while B-DEF measures relative length variation over 21 bones.
Object metrics remain O-ERR, O-DEF, and O-VEL.

Table~\ref{tab:rgb-generation-intercap} shows that GEM achieves lower error rates than the RGB-only finetuned baseline on all six geometry and dynamics metrics.
In particular, B-DEF decreases from 0.122 for the RGB-only finetuned baseline to 0.106 for GEM, indicating that a larger fraction of consecutive frame pairs yield body reconstructions that meet the bone-length stability criterion.
GEMS further reduces B-DEF, O-ERR, O-DEF, and B-TRAJ, achieving the lowest error rates for these four metrics among the compared methods.
Relative to GEM, however, B-ERR in GEMS increases from 0.756 to 0.781 and O-VEL from 0.374 to 0.386.
This is because the trajectory selection score does not use the body: it evaluates consistency only for hands and objects, a combination that is not optimal for allocentric full-body interactions.

\begin{figure*}[tp]
\centering
\includegraphics[width=\textwidth]{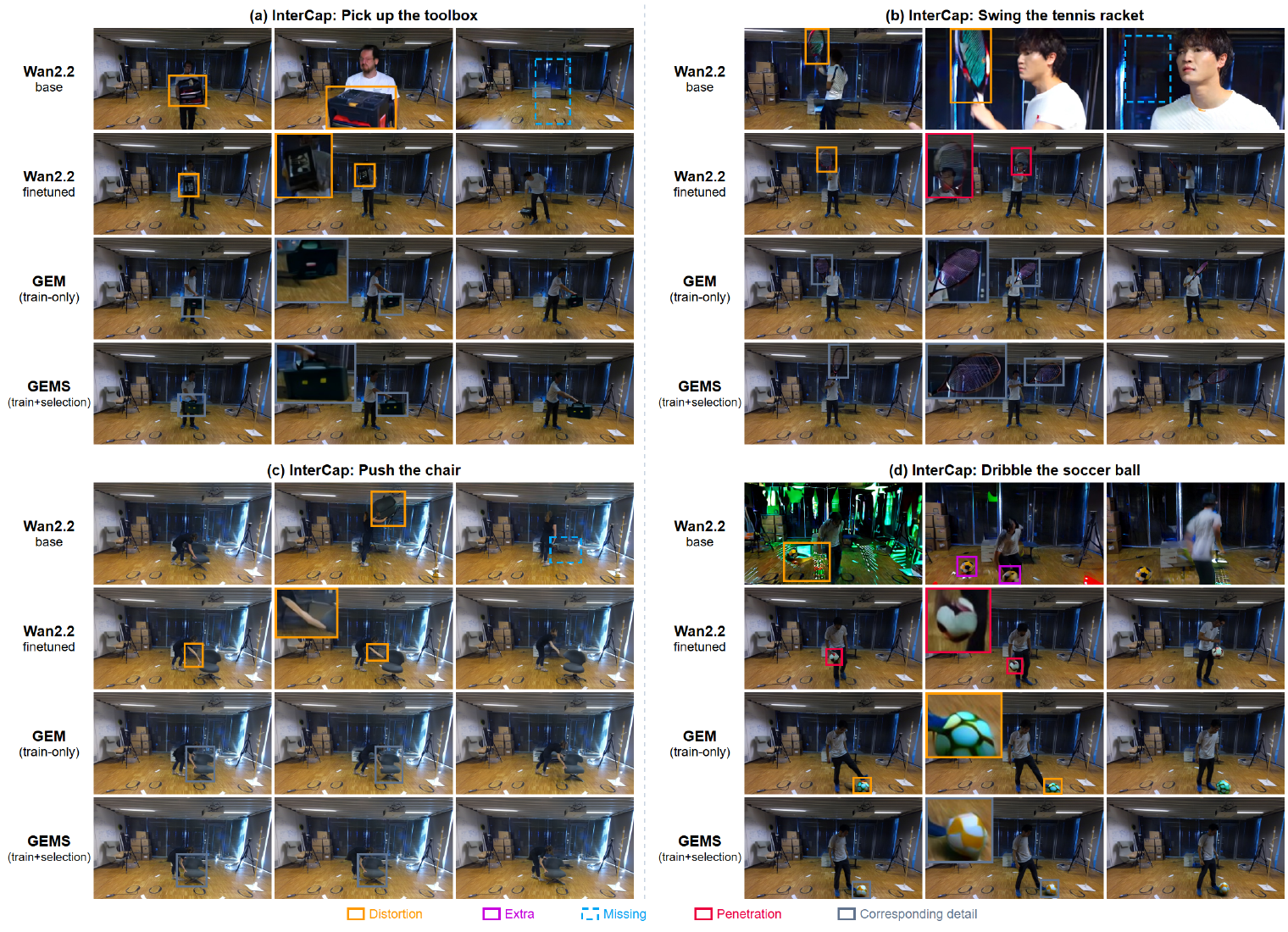}
\caption{
\textbf{Extension to full-body human-object interaction.}
The InterCap clips show a person (a) lifting a toolbox, (b) swinging a tennis racket, (c) pushing a chair, and (d) dribbling a soccer ball.
Each panel compares pretrained Wan2.2, RGB-finetuned Wan2.2, GEM, and GEMS.
Colored boxes highlight visual artifacts, gray boxes indicate corresponding details, and insets enlarge the boxed regions.
GEM better preserves body and object shape across frames than the Wan2.2 baselines, while GEMS further reduces artifacts such as the deformation of the soccer ball in (d).
}
\label{fig:qualitative-intercap}
\end{figure*}

Figure~\ref{fig:qualitative-intercap} presents four examples involving a toolbox, a tennis racket, a chair, and a soccer ball.
Compared with the baselines, our method better preserves both object appearance and human body shape across frames and produces more coherent human-object interactions.
In the chair-pushing example, for instance, the person's arm retains a more natural shape as the chair moves.
The quantitative and qualitative results support extending our framework from egocentric hand-object interactions to third-person full-body interactions, while showing that the benefits of trajectory selection vary across metrics.
The same geometric mapping architecture supports both hand and body meshes through dedicated readout heads.
This flexibility suggests that the architecture could also support other geometric outputs, such as point trajectories for tracking across video frames.

\section{Geometric Probing Across VGMs}
\label{sec:sup-probing}
In Sec.~\ref{sec:geometry-analysis}, we present two findings from probing the pretrained video generation model (VGM) Wan2.2~\cite{wan22}.
First, its features contain recoverable entity-level geometric information, as demonstrated by mask and 3D mesh readouts.
Second, the best tested intermediate features support more accurate readouts than the predicted clean latent, particularly for masks.
Here, we extend this analysis to CogVideoX-5B~\cite{cogvideox} and LTX-Video-13B~\cite{hacohen2024ltx}, two additional VGMs with different architectures.

We follow the probing protocol of Sec.~\ref{sec:geometry-analysis}, with adaptations to each backbone's feature dimensions and latent grid.
All probes use the same 96 training clips and 220 held-out test clips from TACO~\cite{taco}.
For each backbone, we freeze its parameters and separately train instance-conditioned mask and mesh readout heads at six equally spaced depths: layers 7, 14, 21, 28, 35, and 42 for CogVideoX, and layers 8, 16, 24, 32, 40, and 48 for LTX-Video.
We compare pretrained features with two controls: features at the corresponding depths of a frozen, randomly initialized DiT, and the predicted clean latent $\hat z_0$.
Readout heads are trained separately for each representation.

At evaluation, intermediate features and $\hat z_0$ are obtained from the same forward pass on noisy latents of real videos, conditioned on the first frame.
We evaluate hand and object masks using IoU.
Following the main paper, we evaluate hand meshes using MPVPE~\cite{chen2021camera} and object meshes using symmetric Chamfer-L1 distance~\cite{mescheder2019occupancy}, both in millimeters.

\begin{figure}[th]
  \centering
  \includegraphics[width=\linewidth]{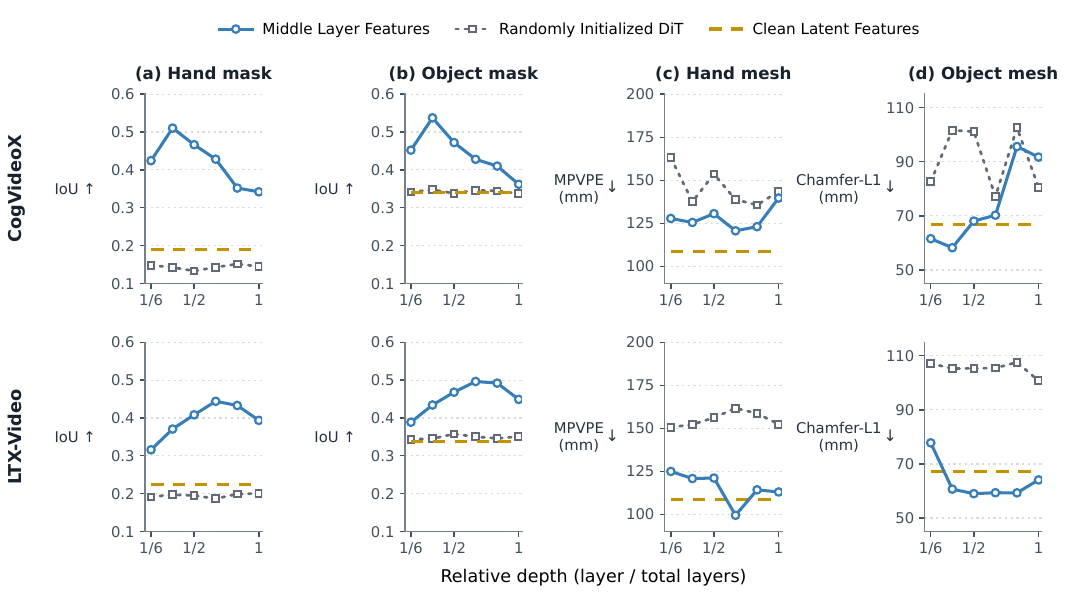}
  \caption{
  \textbf{Geometric probing across pretrained backbones.}
  Results for CogVideoX (top) and LTX-Video (bottom) on the same held-out TACO clips.
  Columns show hand mask IoU, object mask IoU, hand MPVPE, and object Chamfer-L1 distance.
  We compare frozen pretrained DiT features at sampled depths (blue solid, hollow circles), features from a frozen randomly initialized DiT at the corresponding depths (gray dotted, hollow squares), and features of the predicted clean latent $\hat z_0$ (yellow dashed).
  }
  \label{fig:sup-probing}
\end{figure}

Figure~\ref{fig:sup-probing} shows that, for both VGMs, pretrained features at the best sampled depth for each metric yield more accurate mask and mesh readouts than the random-initialization control at the corresponding depth.
For LTX-Video, this advantage holds at all six evaluated depths across all four metrics.
These results extend the first finding in Sec.~\ref{sec:geometry-analysis} to additional VGMs, showing that entity-level geometric cues are recoverable from different pretrained video backbones before geometry-specific enhancement.

Additionally, these results suggest that geometric information is generally more readily recovered from the best sampled intermediate features than from the predicted clean latent.
This trend holds for mask and object mesh readouts in both backbones, as well as for hand mesh readouts in LTX-Video.
For example, in CogVideoX, the best intermediate features yield hand and object mask IoU of 0.51 and 0.54, compared with 0.19 and 0.34 from $\hat z_0$.
The exception is hand mesh probing in CogVideoX, where $\hat z_0$ yields a lower MPVPE than the best sampled intermediate features, although the errors remain relatively close at 108.8 and 120.6 mm, respectively.
These results are broadly consistent with the second finding in Sec.~\ref{sec:geometry-analysis}.

These findings reinforce the motivation in Sec.~\ref{sec:geometry-analysis}: pretrained VGMs already contain entity-level geometric information, but its presence alone does not ensure geometrically consistent RGB generation.
We therefore exploit and further develop their intermediate representations to make entity geometry explicit, enabling us to assess and constrain RGB predictions during denoising.
In practice, the availability of these cues at intermediate depths supports our use of a truncated pretrained DiT for the geometric mapping.

\section{Datasets and Evaluation Metrics}
\label{sec:sup-datasets-metrics}
\subsection{Datasets}
\label{sec:sup-datasets}
We train models on TACO~\cite{taco} and OakInk2~\cite{Oakink2} and evaluate each model on held-out recordings from its training dataset.
For out-of-domain evaluation on H2O~\cite{h2o} and HOI4D~\cite{hoi4d}, we use the trained models without further training.
Across all four datasets, we use 49-frame egocentric RGB clips at a resolution of $672 \times 384$, with hand and object geometry annotations.
We condition generation on the first RGB frame and a text description of the interaction.
For TACO, we use 1,856 training clips and 218 test clips from disjoint sets of recordings.
We uniformly sample 49 frames from each recording and use its action description as the text condition.
For OakInk2, we split recordings into disjoint training and test sets and divide annotated action segments into temporal windows, yielding 1,397 training clips and 168 test clips.
We uniformly sample 49 frames per window and use the corresponding segment description as the text condition.
We retain moving rigid objects that can be represented by a fixed mesh and per-frame rigid poses.
For both datasets, we render instance masks from the annotated hand and object meshes and poses.
For out-of-domain evaluation, we use 43 H2O clips from a recording-level split, paired with their action descriptions, and 122 HOI4D clips of bimanual chair manipulation, selected based on first-frame hand visibility and annotation quality.
Each out-of-domain clip contains two hands and one object.

\subsection{Evaluation Metrics}
\label{sec:sup-evaluation-metrics}
In this section, we describe how we evaluate geometry and dynamics in videos generated by different models.
As discussed in the main paper, we use external reconstruction models to assess shape stability and motion dynamics, two key aspects of physical plausibility in HOI videos.
These models encode priors learned from real data, motivating the use of coherent reconstruction as a proxy for physical plausibility.
Specifically, we evaluate generated RGB videos using an external reconstruction pipeline independent of our learned geometric mapping.
The pipeline uses SAM 3.1~\cite{sam3} for instance masks, HaMeR~\cite{hamer} for hand reconstruction, and SAM 3D~\cite{sam3d} for object reconstruction.
We apply the same pipeline to the corresponding real videos to calibrate our metrics and obtain reference detection tracks.

\noindent\textbf{Failures and Counts.}
We first evaluate three major failure modes in generated videos: entity disappearance, insufficient motion, and incorrect instance counts.
We determine entity presence from the per-frame instance masks produced by SAM 3.1~\cite{sam3}.
An entity is considered detected in a frame if its corresponding mask is non-empty, and undetected otherwise.
Disappearance (DIS) measures the fraction of entities detected in the first frame but subsequently undetected for at least eight consecutive frames.
We average the disappearance indicators over the hand slots and all object instances in each clip.
Stationarity (STA) measures the fraction of instances whose 2D mask-centroid path length falls below a motion threshold in the generated video but exceeds it in the corresponding real reference video.
We compute path lengths by summing centroid distances over adjacent frame pairs with detections in both frames, and average the indicators over instances tracked in both videos within each clip.
Instance-count error (CNT-E) measures whether the detected number of instances in each semantic class differs between the generated and reference videos.
We average this binary mismatch indicator over frames and semantic classes, including hands and distinct object categories.
All three metrics are computed per clip and then averaged equally across clips.

\noindent\textbf{Geometry.}
We evaluate geometric accuracy and temporal shape stability using H-ERR, H-DEF, O-ERR, and O-DEF.
These four metrics report the proportion of evaluated frames or frame pairs that fail to meet a geometric criterion: reconstruction fails, or reconstruction succeeds but its error exceeds a calibrated threshold.
For successful reconstructions, we compute the raw errors as follows.
For H-ERR, we compute the mean Euclidean distance between 21 reconstructed and annotated hand joints after per-frame similarity alignment (PA-MPJPE).
For H-DEF, we compute the absolute change in each of the 20 hand bone lengths between consecutive frames, normalized by that bone's mean length over valid frames and averaged over bones.
For O-ERR, we compute the symmetric Chamfer distance between the reconstructed object and its annotated reference mesh after similarity alignment.
For O-DEF, we compare consecutive reconstructions of the same object using symmetric Chamfer distance after rigid alignment without rescaling, normalized by the bounding-box diagonal of the preceding reconstruction.
We calibrate a separate threshold for each metric and dataset by applying the same reconstruction pipeline to real reference videos, pooling the valid per-frame or per-pair errors across instances and clips, and setting the threshold so that 90\% of these errors fall at or below it.
These thresholds are fixed and shared across all evaluated generation models.
A failed reconstruction or an error above the corresponding threshold receives an indicator of 1 while a successful reconstruction within the threshold receives 0.
For deformation metrics, a frame pair is marked as failed if either reconstruction is unavailable.
We average these indicators over eligible frames or frame pairs for each instance, then equally over instances within each clip and across clips.

\noindent\textbf{Dynamics.}
We evaluate motion relative to the corresponding real reference video using three error rates: H-TRAJ, H-VEL, and O-VEL.
For valid estimates, the raw error for H-TRAJ is the mean Euclidean distance between 21 reconstructed and annotated hand joints in camera coordinates without alignment.
For H-VEL, we compute the absolute difference between the mean joint displacement magnitudes of the reconstructed and annotated hands over consecutive frames.
For O-VEL, we compute the absolute difference between the frame-to-frame displacement magnitudes of the generated object's 2D mask centroid and the projected reference 3D object center.
Threshold calibration, failure handling, and aggregation follow the same procedure as for geometry.

\section{Implementation Details}
\label{sec:sup-implementation}
\subsection{Geometry Loss}
\label{sec:sup-geometry-loss}
In Sec.~\ref{sec:geometric-mapping}, we define the geometric loss as a combination of mask supervision, mesh supervision, and pixel-geometry consistency:
$\mathcal L_{\rm geo}=\mathcal L_{\rm mask}+\mathcal L_{\rm mesh}+\mathcal L_{\rm gc}$.
Here, we provide details of these terms.

\noindent\textbf{Mask Supervision.}
Following previous work~\cite{Mask2Former}, we combine binary cross-entropy (BCE) and soft Dice loss for pixel-level mask supervision:
\begin{equation}
\mathcal L_{\rm mask}
=\ell_{\rm BCE}(\hat M,M)
+\ell_{\rm Dice}(\hat M,M).
\end{equation}
Here, $\hat M$ denotes the predicted instance masks and $M$ denotes the corresponding reference masks.
BCE provides pixel-wise supervision and is averaged over instances, frames, and pixels.
The soft Dice loss complements BCE by penalizing poor foreground overlap, with overlap normalized by the combined predicted and reference foreground mass.
We compute Dice jointly over frames and pixels for each instance and then average the resulting losses over instances.

\noindent\textbf{Mesh Supervision.}
The mesh supervision combines hand and object losses:
$\mathcal L_{\rm mesh}=\mathcal L_{\rm hand}+\mathcal L_{\rm object}$.
We represent hand geometry using the parametric MANO~\cite{mano} model.
The hand loss $\mathcal L_{\rm hand}$ supervises its pose, root translation, and shape parameters:
\begin{equation}
\mathcal L_{\rm hand}
=\mathcal L_{\rm rot}
+\mathcal L_{\rm root}
+\lambda_{\beta}\mathcal L_{\beta}.
\end{equation}
Here, $\mathcal L_{\rm rot}$ is the mean squared error between predicted and reference rotation matrices.
$\mathcal L_{\rm root}$ supervises root translation with Smooth L1 loss.
$\mathcal L_{\beta}$ supervises MANO shape coefficients with Smooth L1 loss.
Both Smooth L1 terms use parameters normalized with their respective training-set statistics.
Specifically, we set $\lambda_{\beta}=0.1$ by default.

For object meshes, we represent each instance by a canonical mesh and a scalar scale shared across the clip, together with per-frame rotation and translation.
Following prior work on template deformation~\cite{AtlasNet,Pixel2Mesh}, we obtain the canonical mesh by predicting vertex offsets from a shared spherical template with fixed connectivity.
The mesh contains 2,048 vertices and 4,092 triangular faces.
The object loss $\mathcal L_{\rm object}$ supervises these components:
\begin{equation}
\begin{aligned}
\mathcal L_{\rm object}={}&
\lambda_{\rm CD}\mathcal L_{\rm CD}
+\lambda_{\rm normal}\mathcal L_{\rm normal}\\
&+\mathcal L_{\rm edge}
+\mathcal L_{\rm lap}\\
&+\mathcal L_{\rm rot}
+\mathcal L_{\rm center}
+\lambda_{\log s}\mathcal L_{\log s}.
\end{aligned}
\end{equation}
$\mathcal L_{\rm CD}$ averages the two directed nearest-neighbor Euclidean distances between surface points sampled from the predicted canonical mesh and the reference point set.
$\mathcal L_{\rm normal}$ encourages unoriented normal consistency at these correspondences.
$\mathcal L_{\rm edge}$ penalizes squared mesh edge lengths.
$\mathcal L_{\rm lap}$ applies uniform Laplacian smoothing.
$\mathcal L_{\rm rot}$ uses the same rotation-matrix loss as for hands.
$\mathcal L_{\rm center}$ supervises object centers with Smooth L1 loss.
$\mathcal L_{\log s}$ supervises object size by applying Smooth L1 loss between the logarithms of the predicted and reference scales.
Both Smooth L1 terms use parameters normalized with their respective training-set statistics.
Specifically, we set $\lambda_{\rm CD}=3.5$, $\lambda_{\rm normal}=0.5$, and $\lambda_{\log s}=0.1$ by default.

\noindent\textbf{Pixel-Geometry Consistency.}
As defined in Eq.~\ref{eq:pixel-geometry-consistency}, $\mathcal L_{\rm gc}=\ell_{\rm Dice}(\hat S,M)+\lambda\cdot\ell_{\rm dist}(\hat P,M)$.
The Dice term is the soft Dice loss between the projected instance mask $\hat S$ of each predicted mesh, rendered differentiably with occlusion between entities taken into account, and its reference mask.
For the distance term, let $D_{k,t}(u)$ denote the Euclidean distance in pixels from image location $u$ to the reference mask region of instance $k$ in frame $t$, which is zero inside the mask.
We define
\begin{equation}
\ell_{\rm dist}(\hat P,M)
=\frac{1}{|\mathcal T|}\sum_{(k,t)\in\mathcal T}
\frac{1}{\delta\,|\hat P_{k,t}|}\sum_{u\in\hat P_{k,t}}D_{k,t}(u),
\end{equation}
where $\hat P_{k,t}$ is the set of projected visible vertices of instance $k$ in frame $t$, $\delta$ is the image diagonal in pixels, and $\mathcal T$ is the set of instance-frame pairs with a non-empty reference mask.
This term pulls projected vertices toward the reference mask even when the projected and reference masks do not overlap, where the Dice term provides little gradient.
We set $\lambda=0.5$ by default.

\subsection{Trajectory Selection}
\label{sec:sup-trajectory-selection}
In this section, we provide additional details of the geometry-guided trajectory selection introduced in Sec.~\ref{sec:trajectory-selection}.
Following the default sampling setup of Wan2.2~\cite{wan22}, we use 50-step UniPC~\cite{unipc} sampling.
Our geometric mapping enables early assessment of candidate geometry, allowing us to perform selection intermittently during denoising without waiting for fully generated videos.
Specifically, we apply selection only at the 4th, 7th, 10th, 13th, 16th, and 19th denoising steps, reducing the number of denoiser evaluations compared with best-of-$N$ selection over fully generated videos.
At each selection step, we retain the standard UniPC update and generate $B=4$ additional candidates using independent Gaussian noise at the next noise level, as in Eq.~\ref{eq:trajectory-proposals}, yielding five candidates in total.
For each candidate, we pass its predicted clean latent to the learned geometric mapping to assess its geometry.

The mapping predicts instance masks and meshes for each candidate.
Following Eq.~\ref{eq:candidate-consistency}, we compute the mask-mesh discrepancy as $d_{k,t}^{(b)}=1-\operatorname{IoU}(\hat M_{k,t}^{(b)},\bar R_{k,t}^{(b)})$, where $\hat M_{k,t}^{(b)}$ is the predicted mask of instance $k$ in frame $t$ of candidate $b$, and $\bar R_{k,t}^{(b)}$ is the projected silhouette of the corresponding predicted mesh, aligned to the centroid of that mask.
The predicted meshes serve as a geometric reference for selecting candidates with consistent entity shapes across frames.
For objects, $m_b$ measures the mean discrepancy in the middle of the clip minus that near its ends, averaged over objects.
The measures $a_b$ and $h_b$ give the full-clip mean discrepancy for objects and hands, respectively.
These three measures guide candidate selection.
We give them equal weight and select the candidate with the lowest joint score:
\begin{equation}
S_b=Z(a_b)+Z(m_b)+Z(h_b),
\end{equation}
where $Z$ standardizes each measure across the five candidates at the current selection step.
We continue denoising from the selected noisy state and complete the steps after the last selection with standard UniPC sampling.

\subsection{Training Setup and Computational Resources}
\label{sec:sup-training-setup}
We train a geometric mapping model and a geometry-constrained generator for each of our two in-domain datasets, TACO~\cite{taco} and OakInk2~\cite{Oakink2}.
We train the mapping for 10,000 updates to predict instance masks and meshes from clean latents of real videos.
We train the generator for 10,000 updates using flow matching and geometric supervision.
The mapping and the generator share the frozen Wan2.2-TI2V-5B~\cite{wan22} backbone, each with its own lightweight rank-8 LoRA~\cite{lora} adapter.
In the mapping model, the mask head reads features from the 15th DiT layer, while the hand and object mesh heads read features from the 25th layer, so the DiT is truncated after layer 25.
For both models, we use AdamW with a weight decay of 0.01. We increase the learning rate linearly to $10^{-4}$ over the first 100 updates and keep it fixed thereafter.
Each run uses four NVIDIA RTX 6000 Ada GPUs with one clip per GPU, giving a global batch size of four clips per update.
The combined training time for the mapping and generator is approximately 30 hours on TACO and 40 hours on OakInk2.

\section{Failure Case Analyses and Limitations}
\label{sec:sup-failure-cases}
In this section, we analyze representative failure cases and discuss the limitations of our approach.

\begin{figure}[!htbp]
  \centering
  \includegraphics[width=\linewidth]{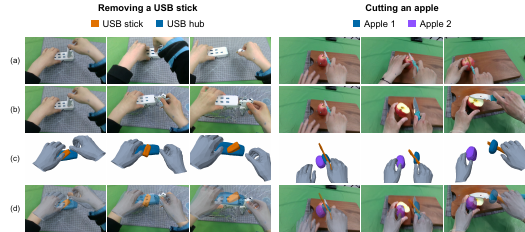}
  \caption{\textbf{Failure cases involving object separation.}
Rows (a)-(d) show the real video, the video generated by GEMS, the predicted meshes, and the same meshes overlaid on the GEMS video, respectively.}
  \label{fig:sup-detachable-failures}
\end{figure}

\noindent\textbf{Object Separation.}
Our method does not explicitly model the separation of an initially connected object or assembly into independently moving parts.
Consequently, GEMS struggles to depict the separation process faithfully.
Figure~\ref{fig:sup-detachable-failures} illustrates this limitation on two OakInk2 test clips.
When the USB stick is pulled from the hub, its casing elongates and remains visually connected to the hub.
When the apple is cut, one of the resulting pieces disappears from view.

\begin{figure}[!htbp]
  \centering
  \includegraphics[width=\linewidth]{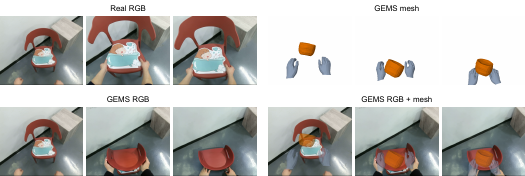}
  \caption{\textbf{Failure case involving unfamiliar objects.}}
  \label{fig:sup-chair-readout}
\end{figure}

\noindent\textbf{Objects with Substantially Different Geometry.}
For objects that differ substantially from the training objects in shape and scale, our geometric mapping can produce incomplete or distorted meshes.
In the HOI4D example in Fig.~\ref{fig:sup-chair-readout}, the predicted mesh fails to recover the chair's backrest, leaving this part without an effective geometric constraint.
As a result, the backrest deforms severely as the chair is lifted in the GEMS video, while retaining its shape in the real video.

\begin{figure}[!htbp]
  \centering
  \includegraphics[width=\linewidth]{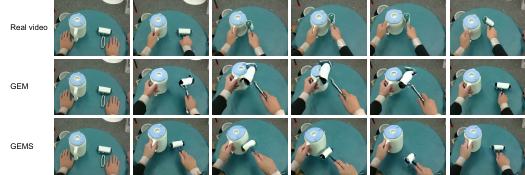}
  \caption{\textbf{Failure case involving uncoordinated hand-object motion.}}
  \label{fig:sup-roller-motion}
\end{figure}

\noindent\textbf{Hand-tool Motion during Contact.}
Our selection criterion does not explicitly assess coordination between interacting entities, so it cannot directly filter out candidates with uncoordinated motion at test time.
In the TACO example in Fig.~\ref{fig:sup-roller-motion}, GEMS reduces the roller stretching seen in GEM, particularly in columns~2-5.
By suppressing these deformations, selection indirectly improves motion consistency between the tool and the grasping hand.

\noindent\textbf{Limitations.}
Our method learns a mapping from RGB video latents to hand and object geometry, but two limitations remain.
First, the mapping provides less reliable geometric guidance for object shapes that differ substantially from those seen during training.
Second, although training encourages shapes and motions consistent with those in real videos, test-time selection evaluates mask-mesh consistency for each entity separately.
Our coarse meshes help preserve the overall positions and shapes of hands and objects, but their surface geometry lacks the precision needed to characterize interactions before, during, and after contact.
In future work, we plan to (1) improve the mapping's ability to generalize to unfamiliar object shapes and (2) explicitly model how entities interact, including the forces they exert during contact, to guide trajectory selection.

\end{document}